\documentclass[10pt,twocolumn,letterpaper]{article}

\usepackage{times}
\usepackage[top=1in,textwidth=6.875in,textheight=8.875in,columnsep=.3125in,nohead]{geometry}
\usepackage[dvipsnames]{xcolor}
\usepackage[hyphens]{url}
\usepackage[numbers,sort&compress]{natbib}
\usepackage[format=plain,labelformat=simple,labelsep=period,font=small]{caption}
\usepackage[shortlabels,inline]{enumitem}
\usepackage{etoolbox}

\setlist[itemize]{noitemsep,leftmargin=*,topsep=0em}
\setlist[enumerate]{noitemsep,leftmargin=*,topsep=0em}

\makeatletter
\renewcommand{\@maketitle}{%
  \newpage\null\vskip .375in
  \begin{center}
    {\Large\bfseries \@title\par}
    \vspace{24pt}
    {\large\lineskip .5em
      \begin{tabular}[t]{c}\@author\end{tabular}\par}
    \vskip .5em
    \vspace{12pt}
  \end{center}%
}
\renewcommand{\section}{%
  \@startsection{section}{1}{\z@}{-10pt plus -2pt minus -2pt}{7pt}{\large\bfseries}}
\renewcommand{\subsection}{%
  \@startsection{subsection}{2}{\z@}{-8pt plus -2pt minus -2pt}{5pt}{\fontsize{11}{13}\selectfont\bfseries}}
\renewcommand{\subsubsection}{%
  \@startsection{subsubsection}{3}{\z@}{-6pt plus -2pt minus -2pt}{3pt}{\normalsize\bfseries}}
\makeatother

\renewenvironment{abstract}{%
  \centerline{\large\bfseries Abstract}%
  \vspace{12pt}\noindent\itshape\ignorespaces
}{\vspace{12pt}}

\newcommand{\maketitlesupplementary}{%
  \clearpage
  \twocolumn[%
    \centering\Large\textbf{From Scan to Scale: Rethinking State-Space Models for Vision}\\
    \vspace{0.5em}Supplementary Material\\
    \vspace{1em}%
  ]%
}

\AtEndPreamble{%
  \usepackage[capitalize]{cleveref}
  \crefname{section}{Sec.}{Secs.}
  \Crefname{section}{Section}{Sections}
  \Crefname{table}{Table}{Tables}
  \crefname{table}{Tab.}{Tabs.}
}

\usepackage{amsmath,amssymb}

\usepackage{booktabs}

\usepackage{graphicx}
\usepackage{multirow}
\usepackage{tabularx}
\usepackage{array}

\title{From Scan to Scale: Rethinking State-Space Models for Vision}
\author{%
  Yejun Jung\textsuperscript{1,2}\qquad
  Dongyun Kim\textsuperscript{2}\qquad
  Sungjoon Choi\textsuperscript{1}\thanks{Corresponding author.}\\[4pt]
  \normalsize\textsuperscript{1}Korea University\qquad
  \textsuperscript{2}Pusan National University
}

\definecolor{linkblue}{rgb}{0.21,0.49,0.74}
\usepackage[pagebackref,breaklinks,colorlinks,allcolors=linkblue,hypertexnames=false]{hyperref}
\hypersetup{pdftitle={From Scan to Scale: Rethinking State-Space Models for Vision},pdfauthor={Yejun Jung, Dongyun Kim, Sungjoon Choi}}

\begin{document}
\setcounter{footnote}{1}
\maketitle
\begin{abstract}
Visual perception integrates local details into progressively
broader spatial context, whereas vision state-space models
(SSMs) typically propagate information along scan paths
over the image plane.
Such spatial scanning imposes an arbitrary traversal order
and relies on fixed-capacity hidden states to integrate
information across regions of different scales.
We take a different approach: propagating information
through scale rather than along spatial scan paths.
We introduce ScaleState, a scan-free selective state-space
operator that treats scale as the recurrence axis.
ScaleState evolves regional hidden states along a quadtree,
where each transition merges four child states into a parent
using region-conditioned gates and incorporates a new
observation at that scale.
Information accumulated at finer scales is carried into
coarser states, while the number of state slots increases
with the size of the represented region.
At each scale, patches read from their corresponding regional
states, and the scale-wise readouts are accumulated to update
the patch features.
This hierarchical recurrence enables information to propagate
across the image in logarithmic steps, without spatial scanning.
As an attention-free token mixer, ScaleState-B achieves
84.5\% Top-1 accuracy on ImageNet-1K
($224\times224$).
In SiT-style flow models, replacing attention with
ScaleState improves $\mathrm{FID}^{50k}$
for ImageNet-1K class-conditional generation
($256\times256$) across all three model sizes
(S/2, B/2, and L/2) after 400K training iterations.
Training ablations evaluate the gate and
readout designs, while inference-time interventions
demonstrate the importance of spatially aligned
regional states and patch-specific readouts
for context aggregation.
\end{abstract}

\section{Introduction}
\label{sec:intro}

State-space models (SSMs) have emerged as efficient alternatives to attention for modeling long-range dependencies.
Selective SSMs such as Mamba~\cite{gu2023mamba} propagate hidden states through input-dependent transitions, enabling sequence modeling at linear cost.
Their success has motivated vision backbones that compete with convolutional and Transformer architectures~\cite{liu2024vmamba,wang2025parallel,xiao2025spatial}.
Yet most Vision SSMs retain a fundamental assumption of sequence modeling: recurrence follows an ordered traversal of the input.

Unlike sequences, images have no canonical traversal order.
Many Vision SSMs therefore impose one through spatial scanning.
Vim~\cite{zhu2024vision} and VMamba~\cite{liu2024vmamba} combine multiple scan directions, GSPN~\cite{wang2025parallel} propagates states line by line, and Spatial-Mamba~\cite{xiao2025spatial} incorporates neighboring states after scanning.
Despite their differences, these methods share the same underlying structure: hidden states propagate across spatial positions.
Consequently, long-range information exchange remains tied to spatial propagation paths, making scan design central to the architecture.

\begin{figure}[!t]
  \centering
  \includegraphics[width=\columnwidth]{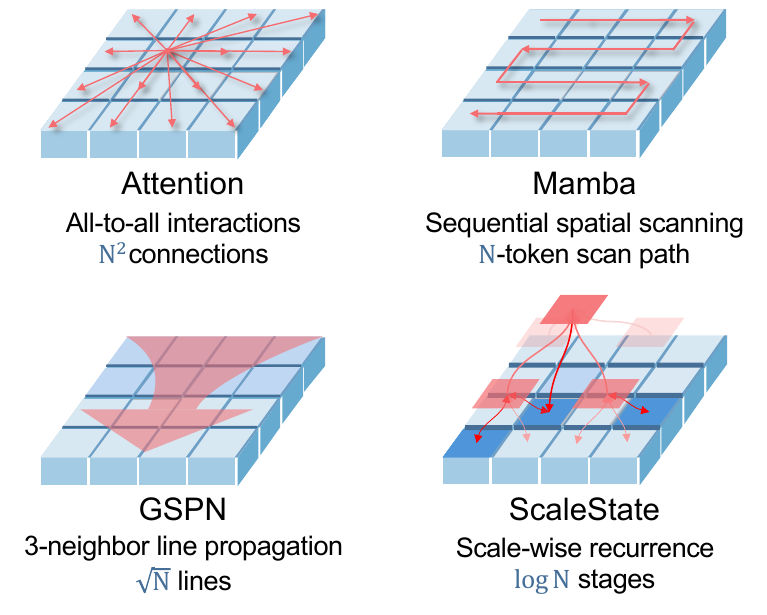}
  \caption{
    \textbf{Information propagation across $N$ image tokens.}
    Attention enables all-to-all interactions through
    $O(N^2)$ connections.
    Vision Mamba~\cite{zhu2024vision,liu2024vmamba}
    propagates states along scans of $N$ tokens,
    while GSPN~\cite{wang2025parallel} propagates across $O(\sqrt{N})$ lines on a square grid.
    In contrast, ScaleState integrates information through
    hierarchical regional states, reaching global context
    in \textbf{$O(\log N)$} scale-wise recurrence steps.
  }
  \label{fig:teaser}
\end{figure}

We reconsider the axis along which recurrence operates.
An image admits a natural hierarchy of scales, where neighboring regions are recursively combined into larger ones.
This hierarchy provides an ordered structure without requiring a traversal of spatial positions.
For an image of $N$ patches, a complete hierarchy allows information from any two positions to reach a shared regional state within $O(\log N)$ transitions.
Rather than optimizing how states scan the image plane, we propose to evolve them along scale.
This shift in the recurrence axis enables global information integration without spatial scanning (\cref{fig:teaser}).

We introduce ScaleState, a \textbf{scan-free selective SSM} that realizes this formulation.
Its hidden states are organized on a quadtree, with recurrence progressing from fine to coarse regions.
The number of state slots increases at coarser scales to accommodate broader context.
This allows the states to represent broader regional
context while keeping computational cost low.
For a fixed input, each transition is affine in the hidden states, preserving the structure of a selective state-space recurrence with scale replacing the sequence index.

Crucially, the fine-to-coarse recurrence does not impose a one-way flow of patch features.
Within each block, the patch grid retains its resolution and interacts with regional states at every scale.
Patch features provide observations for state formation, while each patch retrieves context from its corresponding regional state through feature-dependent readouts.
These readouts are accumulated into the output, with the input features remaining fixed throughout the recurrence.
Thus, hidden states integrate information across scales, while individual patches access context from multiple levels of the hierarchy.
Unlike feature pyramids~\cite{lin2017feature} and U-Nets~\cite{ronneberger2015u}, scale defines the recurrence itself rather than a sequence of feature transformations.
This also distinguishes ScaleState from QuadMamba~\cite{xie2024quadmamba}, which uses a quadtree to organize spatial scanning.

We evaluate the same attention-free ScaleState operator
in two settings: hierarchical backbones for ImageNet-1K
($224\times224$) classification~\cite{deng2009imagenet} and isotropic
SiT-style flow models for class-conditional ImageNet-1K
($256\times256$) generation~\cite{ma2024sit}.
On ImageNet-1K classification, ScaleState-B achieves 84.5\%
Top-1 accuracy (\cref{tab:imagenet_architecture}).
For image generation, ScaleState achieves
$\mathrm{FID}^{50k}$ scores of 51.3, 30.1, and 16.2 at
S/2, B/2, and L/2, respectively
(\cref{tab:dit_sit_comparison}).

\begin{figure}[!t]
  \centering
  \includegraphics[width=\columnwidth]{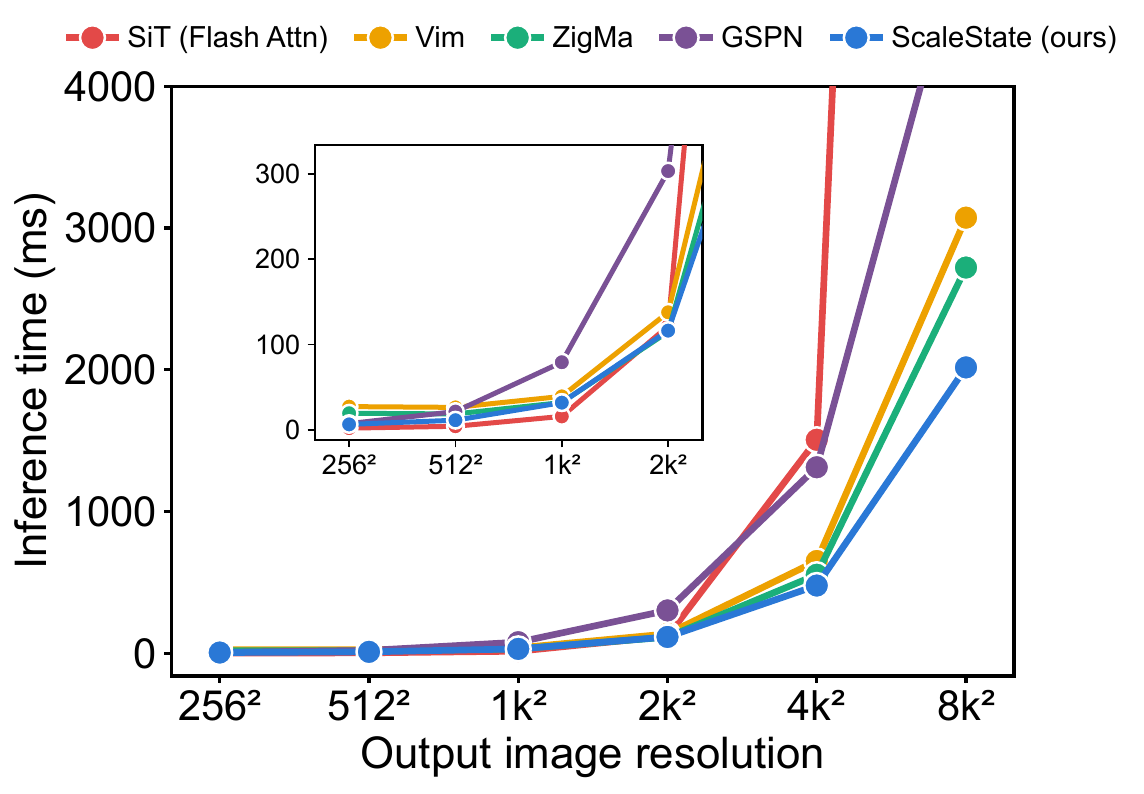}
  \caption{
    \textbf{Inference latency across image resolutions.}
    Single-step inference at batch size 1 on an RTX A6000.
    Resolutions denote output image size; all backbones operate
    on the corresponding $8\times$-downsampled VAE latent.
    For ScaleState, we adjust the recurrence depth $Z$
    to maintain a full-image receptive field at each resolution.
    ScaleState achieves the lowest measured latency
    from $4\mathrm{k}^2$ onward.
    The inset shows the low-resolution regime.
  }
  \label{fig:inference_graph}
\end{figure}

Beyond its architectural generality, ScaleState offers
a structural advantage in computational efficiency.
Its scale-wise transitions operate on parallel regional states,
avoiding sequential scanning.
At $8\mathrm{k}^2$ resolution, ScaleState is
$12.3\times$ faster than FlashAttention-based SiT,
$2.6\times$ faster than GSPN, and $1.3$--$1.5\times$
faster than Mamba-based backbones.
It achieves the lowest measured latency among the
compared backbones from $4\mathrm{k}^2$ onward
(\Cref{tab:latency_resolution,fig:inference_graph}).

Our contributions are summarized as follows:
\begin{itemize}
  \item We formulate a \textbf{scan-free selective SSM}
  that shifts recurrence from spatial positions to
  hierarchical scales, enabling global information
  integration within $O(\log N)$ recurrence depth
  (\cref{sec:scale_axis,sec:scale_step}).

  \item We introduce \textbf{ScaleState, a general-purpose
  vision backbone operator} built on quadtree-organized
  regional states with scale-adaptive capacity and
  patch-specific readouts. It preserves dense patch
  representations and supports both hierarchical
  and isotropic architectures without attention
  (\cref{sec:arch}).

  \item We demonstrate the \textbf{effectiveness and efficiency}
  of ScaleState in image classification and generation,
  supported by component analyses and resolution-scaling
  benchmarks. ScaleState achieves the lowest latency among compared backbones from
  $4\mathrm{k}^2$ onward (\cref{sec:experiments}).
\end{itemize}

\section{Related Work}
\label{sec:related}

\paragraph{Recurrences over the image plane.}
Recurrent models of images sweep a state across rows and columns, as in multi-dimensional RNNs~\cite{graves2007multi} and ReNet~\cite{visin2015renet}.
Selective SSMs~\cite{gu2023mamba} revived this idea with linear-time, input-dependent recurrences.
Vim~\cite{zhu2024vision} and VMamba~\cite{liu2024vmamba} flatten patches along two or four scan directions, and later work changes the order with local windows~\cite{huang2024localmamba}, zigzag paths~\cite{hu2024zigma}, dilated sampling~\cite{pei2025efficientvmamba}, fractal curves~\cite{xiao2025boosting} or scan axes that alternate across layers~\cite{li2024mamba}.
Multi-dimensional SSMs define the state on the grid itself~\cite{nguyen2022s4nd,baron20242,wang2024v2m,zhang20252dmamba,baty2024mamba2d}, for example receiving it from the top and left neighbors~\cite{baron20242}.
Spatial-Mamba~\cite{xiao2025spatial} fuses neighboring states after the scan, and GSPN~\cite{wang2025parallel} scales the spatial propagation network~\cite{liu2017learning} into a backbone that propagates line by line.
Other linear recurrences, such as
RWKV~\cite{duan2025vision},
xLSTM~\cite{alkin2025vil}, and Mamba-like linear
attention~\cite{han2024demystify}, also model spatially
ordered visual tokens.
These approaches primarily organize information
propagation around spatial positions.
In contrast, ScaleState defines state transitions
between regional representations rather than
along spatial positions.

\begin{figure*}[t]
  \centering
  \includegraphics[width=\linewidth]{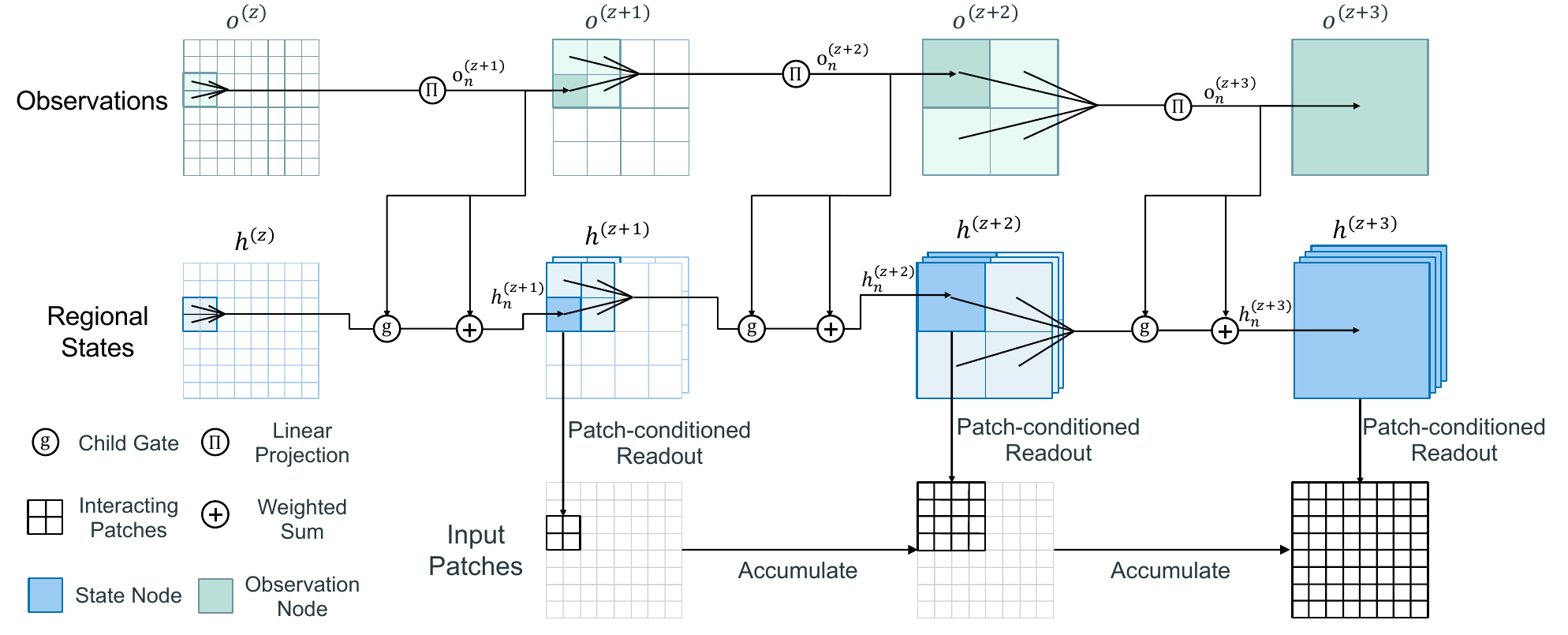}
  \caption{
    \textbf{Overview of the ScaleState operation.}
    A fixed patch map supplies a hierarchy of regional observations.
    At each scale, observation-dependent gates weight four ordered child states,
    a learned transform maps them into parent slots, and observation injection
    and channel mixing complete the parent state.
    Each patch reads its ancestor state using its own feature-dependent coefficients.
    Scale-wise updates accumulate in a separate output map, while the input to
    the observations and readout heads remains fixed.
  }
  \label{fig:method}
  \label{fig:rz_operator_figure}
\end{figure*}

\paragraph{Trees and quadtrees.}
MambaTree~\cite{xiao2024mambatree} dynamically
constructs a tree from spatial relationships
and input features, while
GG-SSM~\cite{zubic2025gg} builds a
feature-dissimilarity graph and extracts a
minimum spanning tree for state propagation.
Both introduce graph construction as an
additional modeling mechanism to enable
state propagation over input-dependent
topologies.
QuadMamba~\cite{xie2024quadmamba} instead
uses adaptive quadtree partitioning to
construct locality-aware scan sequences.
These approaches enhance spatial state
propagation by adapting its topology or
scan paths, rather than changing the
recurrence axis.
QuadTree attention~\cite{tang2022quadtree}
uses hierarchical attention to select token
interactions, while classical multiscale
models~\cite{chou1994multiscale,willsky2002multiresolution}
study stochastic estimation and data fusion
on resolution trees.
In contrast to graph- and scan-based approaches,
ScaleState defines recurrence itself along the
scale axis, evolving regional hidden states
over a predefined hierarchy without
constructing adaptive propagation paths.

\paragraph{Combining scales in deep networks.}
Feature pyramids~\cite{lin2017feature},
U-Nets~\cite{ronneberger2015u},
HRNet~\cite{sun2019deep}, and multigrid
networks~\cite{ke2017multigrid}
exchange features between resolutions,
while hierarchical
backbones~\cite{liu2021swin,wang2021pyramid,liu2024vmamba}
downsample between stages.
MSVMamba~\cite{shi2024multi} scans downsampled
feature maps in parallel and fuses their output,
while scale-recurrent
networks~\cite{tao2018scale} process images repeatedly
 from coarse to fine resolutions.
These methods organize multi-scale computation
across stages, branches, or repeated passes.
ScaleState performs hierarchical
context aggregation within each backbone block,
while maintaining a fixed-resolution patch grid.

\paragraph{Backbones for diffusion and flow models.}
DiT~\cite{peebles2023scalable} and
U-ViT~\cite{bao2023all} established Transformers
as diffusion backbones, while
SiT~\cite{ma2024sit} extended this framework
to interpolant-based flow models.
Alternatives to standard self-attention include sequence-based SSM backbones~\cite{yan2024diffusion,fei2024scalable,hu2024zigma,teng2024dim} and gated linear attention~\cite{zhu2025dig}.
Separately, VAR~\cite{tian2024visual} generates
images through next-scale prediction, and
M-VAR~\cite{ren2024m} models dependencies
between generation scales using Mamba.
Unlike these scale-wise processes,
ScaleState uses regional states to exchange
context among latent patches within each
evaluation of the flow backbone.

\section{Method}
\label{sec:method}

ScaleState enables each patch to access spatial context
at multiple scales without scanning the image plane.
To this end, we organize regional observations and
hidden states into a quadtree.
Each observation retains regional input information
in a compact form, while its hidden state uses this
observation to selectively transform and integrate
information from its child regions.
Each patch then interacts with context from its corresponding
regional states across scales, accumulating information
from local to global regions to update its features.
\Cref{fig:method} illustrates this operation.

\subsection{ScaleState Operation}
\label{sec:rz_operation}
\label{sec:scale_axis}
\label{sec:scale_step}

We denote the recurrence step along the quadtree by
$z=0,\ldots,Z$, where each step integrates information
over progressively larger spatial regions.
Starting from individual patches at $z=0$,
each parent hidden state selectively transforms
information from its four child states and integrates
it with the preserved input information from its
regional observation.
For example, a $16\times16$ grid of hidden states progressively
shrinks to $8\times8$, $4\times4$, $2\times2$, and $1\times1$.

Let $x\in\mathbb{R}^{E\times H\times W}$ denote a grid of
$N=HW$ patch features with $E$ channels.
Each node $n$ at scale $z$ represents a region
of up to $2^z\times2^z$ patches, with hidden state
$h_n^{(z)}\in\mathbb{R}^{E\times S_z}$,
where $S_z$ is the number of $E$-dimensional state slots
and $S_0=1$.
The child nodes of $n$ are denoted by $\mathrm{ch}(n)$.
We increase the number of state slots at coarser scales
to accommodate a broader spatial context.
As shown in \Cref{tab:state_mixer}, this design reduces
state-mixing costs compared with a single dense state
of the same total dimension.
Throughout the recurrence, the input $x$ remains fixed
at its original resolution.

\begin{table}[t]
\centering
\small
\caption{
Comparison of parameter counts and computational costs
between multiple state slots and a single dense state vector
with equal total dimension ($3744$).
}
\label{tab:state_mixer}
\begin{tabular}{lrr}
\toprule
State Mixer & Params (M) & MACs (M) per Region \\
\midrule
6 slots $\times$ 624 dim          & 0.4  & 2.3 \\
1 slot $\times$ 3744 dim & 14.0 & 14.0 \\
\bottomrule
\end{tabular}
\end{table}

\subsubsection{Hidden-state Transformation}
\label{sec:state_transform}

The recurrence starts from local patch features, with one state
initialized at each patch position $p$ :
\begin{equation}
  h_p^{(0)}=\bigl[W_b\,\mathrm{LN}_1(x_p)\bigr]\odot x_p,
  \label{eq:state_init}
\end{equation}
where $\mathrm{LN}_1$ denotes layer normalization, $W_b$ is a learned
linear projection, and $\odot$ denotes element-wise multiplication.

As states are merged into larger regions, the input content
of the parent region guides each child's contribution.
A learned observation pyramid supplies this regional context:
\begin{equation}
  o_p^{(0)}=x_p,\qquad
  o_n^{(z)}=\Pi_z\!\left(
    \{o_c^{(z-1)}\}_{c\in\mathrm{ch}(n)}
  \right).
  \label{eq:observe}
\end{equation}
Each learned linear map $\Pi_z$ aggregates the four spatially
ordered child observations independently for each channel.
It produces $S_z$ slots, giving
$o_n^{(z)}\in\mathbb{R}^{E\times S_z}$
the same shape as the parent state.
The entire observation pyramid is computed from the fixed input $x$.

A linear head predicts child-gate logits
$\ell_{n,c}^{(z)}\in\mathbb{R}^{E}$ from the observation
after layer normalization over channels and slots.
The child weights are
\begin{equation}
  g_{n,c}^{(z)}=
  \frac{\sigma(\ell_{n,c}^{(z)})}
       {\sum_{c'\in\mathrm{ch}(n)}\sigma(\ell_{n,c'}^{(z)})},
  \label{eq:gate}
\end{equation}
where $\sigma$ is the sigmoid function and the sum runs over
valid children independently for each channel.
The parent state combines these weighted child states
with the regional observation:
\begin{equation}
\begin{aligned}
  h_n^{(z)}=(I+M)\Big[&
    T_z\!\left(
      \{g_{n,c}^{(z)}\odot h_c^{(z-1)}\}_{c\in\mathrm{ch}(n)}
    \right)\\
    &+a_n^{(z)}\odot o_n^{(z)}\Big].
\end{aligned}
\label{eq:transport}
\end{equation}
The transform $T_z$ combines the four ordered child states
into $S_z$ parent slots.
It mixes information across child positions and slots,
processing groups of four channels together.

The observation term $a_n^{(z)}\odot o_n^{(z)}$
injects input-derived regional features,
complementing the transformed child states.
A separate linear head predicts the channel-wise weight
$a_n^{(z)}\in\mathbb{R}^{E}$ from the normalized observation.
Finally, $I+M$ mixes the channels of each slot, with $M$
a learned linear map shared across scales and $I$ the identity.

For each child, the same gate is applied to all its slots.
The injection weight is also shared across slots,
although each slot receives its own observation.
Both types of coefficients are additionally shared within
groups of up to 64 channels.
Zero-padded children at grid boundaries are excluded
from gate normalization.

For fixed $x$, the observations and coefficients are fixed as well.
Each update therefore transforms the child states linearly
and adds a regional observation term.
This gives an affine state recurrence with input-dependent
coefficients.
\subsubsection{Patch--State Interaction}
\label{sec:token_state_interaction}

Each patch retrieves context from its regional state using
coefficients predicted from its own features.
Let $\mathrm{anc}_z(p)$ denote the unique ancestor node of patch $p$
at scale $z$.
A readout head maps $\mathrm{LN}_z(x_p)$ to channel-wise
coefficients $C_{p,s}^{(z)}\in\mathbb{R}^{E}$ for each slot $s$.
The head uses a shared low-dimensional projection followed by
a scale-specific expansion, together with a direct
channel-wise term:
\begin{equation}
\begin{aligned}
  \xi_p^{(z)} &= \mathrm{LN}_z(x_p),\\
  C_{p,s}^{(z)}
  &= \bigl[W_r^{(z)}W_q\xi_p^{(z)}\bigr]_s
  + d_s^{(z)}\odot\xi_p^{(z)}.
\end{aligned}
\label{eq:read_coefficients}
\end{equation}
The bias-free projections
$W_q\in\mathbb{R}^{d_q\times E}$ and
$W_r^{(z)}\in\mathbb{R}^{(ES_z)\times d_q}$
compress and expand the features, respectively,
with the bracketed term selecting the $s$-th
$E$-dimensional vector.
This factorization reduces projection costs while
allowing channel mixing, whereas
$d_s^{(z)}\in\mathbb{R}^{E}$ provides a channel-wise path that bypasses the bottleneck.
Within each block, $W_q$ is shared across scales,
while $W_r^{(z)}$, $d_s^{(z)}$, and $\mathrm{LN}_z$ are
scale-specific; all are shared across patch positions.

The readout at patch $p$ is
\begin{equation}
  r_p^{(z)}=\sum_{s=1}^{S_z}
    C_{p,s}^{(z)}\odot h_{\mathrm{anc}_z(p),s}^{(z)}.
  \label{eq:read}
\end{equation}

We combine this readout with a weighted copy of the patch's
own features:
\begin{equation}
  u_p^{(z)}
  =r_p^{(z)}+\bigl[W_D\,\mathrm{LN}_z(x_p)\bigr]\odot x_p,
  \label{eq:local_update}
\end{equation}
where $W_D$ is a learned linear projection shared across scales.
We then apply a soft cap and accumulate the updates over all
scales $z \geq 1$:
\begin{equation}
\begin{aligned}
  \phi(u)&=\frac{u}{\sqrt{1+\|u\|_2^2/E}},\\
  \operatorname{ScaleState}(x)_p
  &=x_p+\sum_{z=1}^{Z}\alpha_z\odot\phi(u_p^{(z)}).
\end{aligned}
\label{eq:write}
\end{equation}
The function $\phi$ rescales each update so that
its root mean square stays below one before weighting.
The learned vector $\alpha_z\in\mathbb{R}^{E}$ controls
each scale's contribution separately for each channel.
Here, $Z$ is the recurrence depth.

Patches in the same region therefore read the same state
with different coefficients.
Together, observation injection, state propagation,
and patch-specific readouts enable token mixing: patch information
enters regional states, propagates to larger regions, and
returns to individual patches through their readouts.
The resulting updates accumulate only in the output.
The input $x$ used by the observations, gates, and readout heads
remains fixed throughout the recurrence.

During training, level-drop regularization randomly masks
selected scale-wise output contributions while leaving
the state recurrence intact.
For classification, we drop contributions at $z=1,2$ with
probability $0.1$ in stage 3 and $0.2$ in stage 4,
rescaling retained contributions by the inverse keep probability.

\subsection{ScaleState Architecture}
\label{sec:arch}

\paragraph{Block.}
We place the regional operation between local spatial mixing and a channel FFN.
For an input $y$ with $C$ channels, a linear projection expands the width to $E=1.5C$, and a $7\times7$ depthwise convolution mixes nearby patches before they enter the regional states:

\begin{equation}
\begin{aligned}
  x &= \mathrm{DW}_{7\times7}
    \left(W_{\mathrm{in}}\mathrm{LN}_{\mathrm{in}}(y)\right),\\
  \widetilde y &= y + W_{\mathrm{out}}\,
    \mathrm{GRN}\left(
      \mathrm{LN}_{\mathrm{out}}(\mathrm{ScaleState}(x))
    \right),\\
  y_{\mathrm{out}} &= \widetilde y +
    \mathrm{FFN}\left(
      \mathrm{LN}_{\mathrm{ffn}}(\widetilde y)
    \right).
\end{aligned}
\label{eq:block}
\end{equation}

Here, $W_{\mathrm{in}}\in\mathbb{R}^{E\times C}$
and $W_{\mathrm{out}}\in\mathbb{R}^{C\times E}$
are channel projections.
The three layer normalization operations are applied
at the block input, after ScaleState, and before the FFN,
respectively.
GRN~\cite{woo2023convnext} denotes global response normalization.
The convolution exchanges information across neighboring
tree-region boundaries, the regional operation aggregates
context over scales, and the FFN transforms channels
at each patch.
The FFN uses GELU and a hidden width of
$\lfloor 3.1875C \rfloor$.
Each block initializes new regional states from its own
input and passes the updated patch features to the next block.

\paragraph{Classification.}
Following the conventional hierarchical vision framework,
we arrange the ScaleState blocks in four stages with
progressively reduced spatial resolution and increased
channel width.
A convolutional stem consisting of two stride-2 $3\times3$
convolutions embeds a $224\times224$ image into a
$56\times56$ patch grid, followed by a stride-2 $3\times3$
convolution between stages.

We use recurrence depths $Z_i=(2,2,4,3)$.
The first two stages aggregate states within $4\times4$ patch
regions, limiting the number of readouts on the larger
feature grids.
The last two stages reach a single root, allowing every patch
to read a state covering the entire stage grid.
This allocation is intended to concentrate global
aggregation in deeper stages while retaining local detail
in the earlier stages.
Layer normalization, global average pooling, and a linear
head produce the class prediction.

\paragraph{Generation.}
For image generation, we preserve the patch grid throughout the backbone so that each output patch remains spatially aligned with the latent being modeled.
A pretrained VAE encodes a $256\times256$ image into a $4\times32\times32$ latent, and a stride-2 $2\times2$ convolution embeds it into a $16\times16$ patch grid.
Each block uses $Z=4$ and slots $(1,2,3,4,6)$, giving every patch access to regional states up to the full latent grid.

We sum an MLP-transformed sinusoidal timestep embedding and a learned class embedding to condition the blocks through adaptive layer normalization.
Each block has its own modulation head, whose channel-wise scale and shift are shared by the operator and FFN pre-normalization layers.
As in classification, hidden states are initialized anew in each block.
The final features undergo layer normalization, linear projection, and unpatchifying to predict a $4\times32\times32$ velocity field.
We train with a velocity-matching objective along a linear interpolant between Gaussian noise and data latents.

Specific model configurations are provided in
\Cref{sec:sup_configurations} of the supplementary material.
\section{Experimental Results}
\label{sec:experiments}

\subsection{Datasets and Training Details}
\label{sec:training-details}

\begin{table*}[t]
\centering
\caption{
Comparison of vision backbone architectures on ImageNet-1K
($224\times224$) classification at tiny and base scales.
}
\label{tab:imagenet_architecture}

\begin{minipage}[t]{0.49\textwidth}
\vspace{0pt}
\centering
\resizebox{\linewidth}{!}{%
\begin{tabular}{@{}llrrr@{}}
\toprule
Model
& Architecture
& \shortstack{Params\\(M)}
& \shortstack{MACs\\(G)}
& \shortstack{Top-1\\(\%) $\uparrow$} \\
\midrule

ConvNeXt-T~\cite{liu2022convnet}
& ConvNet & 28 & 4.5 & 82.1 \\
MambaOut-T~\cite{yu2025mambaout}
& ConvNet & 27 & 4.5 & 82.7 \\
InceptionNeXt-T~\cite{yu2024inceptionnext}
& ConvNet & 28 & 4.2 & 82.3 \\
\midrule

DeiT-S~\cite{touvron2021training}
& Transformer & 22 & 4.6 & 79.9 \\
Swin-T~\cite{liu2021swin}
& Transformer & 28 & 4.5 & 81.2 \\
CSWin-T~\cite{dong2022cswin}
& Transformer & 23 & 4.3 & 82.8 \\
\midrule

Vim-S~\cite{zhu2024vision}
& SSM & 26 & 5.1 & 80.5 \\
VMamba-T~\cite{liu2024vmamba}
& SSM & 30 & 4.9 & 82.6 \\
Mamba-2D-S~\cite{li2024mamba}
& SSM & 24 & --- & 81.7 \\
\midrule

VRWKV-S~\cite{duan2025vision}
& RWKV & 24 & 4.6 & 80.1 \\
ViL-S~\cite{alkin2025vil}
& xLSTM & 23 & 5.1 & 81.5 \\
GSPN-T~\cite{wang2025parallel}
& Line & 30 & 5.3 & \textbf{83.0} \\
\midrule

\textbf{ScaleState-T} (ours)
& Regional SSM
& 31 & 3.7 & 82.6\\

\bottomrule
\end{tabular}%
}
\end{minipage}
\hfill
\begin{minipage}[t]{0.49\textwidth}
\vspace{0pt}
\centering

\resizebox{\linewidth}{!}{%
\begin{tabular}{@{}llrrr@{}}
\toprule
Model
& Architecture
& \shortstack{Params\\(M)}
& \shortstack{MACs\\(G)}
& \shortstack{Top-1\\(\%) $\uparrow$} \\
\midrule

ConvNeXt-B~\cite{liu2022convnet}
& ConvNet & 89 & 15.4 & 83.8 \\
MambaOut-B~\cite{yu2025mambaout}
& ConvNet & 85 & 15.8 & 84.2 \\
InceptionNeXt-B~\cite{yu2024inceptionnext}
& ConvNet & 87 & 14.9 & 84.0 \\
\midrule

DeiT-B~\cite{touvron2021training}
& Transformer & 86 & 17.5 & 81.8 \\
Swin-B~\cite{liu2021swin}
& Transformer & 88 & 15.4 & 83.5 \\
CSWin-B~\cite{dong2022cswin}
& Transformer & 78 & 15.0 & 84.2 \\
\midrule

Vim-B~\cite{zhu2024vision}
& SSM & 98 & 17.5 & 81.9 \\
VMamba-B~\cite{liu2024vmamba}
& SSM & 89 & 15.4 & 83.9 \\
Mamba-2D-B~\cite{li2024mamba}
& SSM & 92 & --- & 83.0 \\
\midrule

VRWKV-B~\cite{duan2025vision}
& RWKV & 94 & 18.2 & 82.0 \\
ViL-B~\cite{alkin2025vil}
& xLSTM & 89 & 18.6 & 82.4 \\
GSPN-B~\cite{wang2025parallel}
& Line & 89 & 15.9 & 84.3 \\
\midrule

\textbf{ScaleState-B} (ours)
& Regional SSM
& 99 & 12.3 & \textbf{84.5} \\

\bottomrule
\end{tabular}%
}
\end{minipage}

\end{table*}

\begin{table}[t]
\centering
\caption{Comparison of DiT, SiT and ScaleState across model sizes. All models are
aligned to DiT’s 400K-iteration training settings without classifier-free guidance for fairness.}
\label{tab:dit_sit_comparison}
\begin{tabular}{lccc}
\toprule
Model & Params(M) & GFLOPs & $\mathrm{FID}^{50k} \downarrow$ \\
\midrule
DiT-S/2~\cite{peebles2023scalable} & 33  & 6.06  & 68.4 \\
SiT-S/2~\cite{ma2024sit} & 33  & 6.06  & 57.6 \\
ScaleState-S/2  & 38  & 5.67  & \textbf{51.3 } \\
\midrule
DiT-B/2~\cite{peebles2023scalable} & 130 & 23.01 & 43.5 \\
SiT-B/2~\cite{ma2024sit} & 130 & 23.01 & 33.0 \\
ScaleState-B/2  & 138 & 22.29 & \textbf{30.1 } \\
\midrule
DiT-L/2~\cite{peebles2023scalable} & 458 & 80.71 & 23.3 \\
SiT-L/2~\cite{ma2024sit} & 458 & 80.71 & 18.8 \\
ScaleState-L/2  & 478 & 78.90 & \textbf{16.2 } \\
\bottomrule
\end{tabular}
\end{table}

\paragraph{Datasets.}
We evaluate our architecture on ImageNet-1K~\cite{russakovsky2015imagenet}
for image classification and class-conditional image generation
at resolutions of $224\times224$ and $256\times256$, respectively.
For architectural analyses, we use a fixed
100-class subset of ImageNet, denoted ImageNet-100.

\paragraph{Classification training.}
We follow the training recipe of
GSPN~\cite{wang2025parallel},
training ScaleState on ImageNet-1K from scratch
for 300 epochs, without external pretraining
or knowledge distillation.
We use AdamW with an effective batch size of 1,024
for both tiny and base scales,
and apply MESA regularization~\cite{du2022sharpness}.
Further training details are provided in
\Cref{sec:sup_classification_training}
of the supplementary material.

\paragraph{Generation training.}
For class-conditional ImageNet-1K generation,
we train ScaleState using a linear flow-matching
objective in the latent space of a pretrained VAE.
We train all ScaleState variants for 400K iterations
using AdamW with a global batch size of 256.
We maintain an exponential moving average (EMA)
of the model weights with a decay rate of $0.9999$.
Additional training details are provided in
\Cref{sec:sup_generation_training}
of the supplementary material.

\paragraph{Evaluation.}
For classification, we report single-crop Top-1 accuracy
at $224\times224$ resolution using bicubic resizing and
center cropping. For generation, we report
$\mathrm{FID}^{50k}$ using 50,000 EMA-generated samples
with the Heun solver (250 NFEs), a CFG scale of 1.0,
and the ADM evaluation suite with ImageNet training-set
reference statistics.

\begin{table*}[t]
\centering
\caption{
Single-step inference latency of class-conditional
generation backbones across output resolutions
(batch size 1, $8\times$-downsampled VAE latent,
RTX A6000).
ScaleState increases recurrence depth with resolution
to maintain a full-image receptive field.
Speedup is the baseline-to-ScaleState latency ratio
at $8\mathrm{k}^2$.
OOM denotes out of memory; best latency in bold.
}
\label{tab:latency_resolution}
\begin{tabular}{lcrrrrrrr}
\toprule
\multirow{2}{*}{Model}
& \multirow{2}{*}{Params (M)}
& \multicolumn{6}{c}{Inference latency per resolution (ms)}
& \multirow{2}{*}{\shortstack{Ours speedup ($\times$)\\at $8\mathrm{k}^2$}} \\
\cmidrule(lr){3-8}
& & $256^2$ & $512^2$ & $1\mathrm{k}^2$
& $2\mathrm{k}^2$ & $4\mathrm{k}^2$ & $8\mathrm{k}^2$ & \\
\midrule
SiT-B/2 (Self-Attn)~\cite{ma2024sit}  & 130 & 2.05 & 5.54 & 37.3 & 549.9 & OOM & OOM & -- \\
SiT-B/2 (FlashAttn)~\cite{ma2024sit}  & 130 & \textbf{1.96} & \textbf{4.13} & \textbf{15.7} & 121.5 & 1{,}507 & 24{,}868 & 12.3 \\
GSPN-B/2~\cite{wang2025parallel}      & 137 & 7.27 & 21.4 & 79.2 & 303.4 & 1{,}313 & 5{,}173 & 2.6 \\
Vim-B/2~\cite{zhu2024vision}          & 141 & 27.2 & 26.3 & 39.2 & 137.8 & 652 & 3{,}073 & 1.5 \\
ZigMa-B/2~\cite{hu2024zigma}          & 136 & 19.4 & 18.6 & 32.0 & \textbf{115.0} & 555 & 2{,}721 & 1.3 \\
\midrule
\textbf{ScaleState-B/2 (ours)}
& 138 & 6.35 & 11.3 & 31.9
& 116.3 & \textbf{479} & \textbf{2{,}017} & \\
\bottomrule
\end{tabular}
\end{table*}

\subsection{Image Classification}

We evaluate ScaleState as a vision backbone on
ImageNet-1K classification ($224\times224$).
To assess the effectiveness of individual
context-mixing mechanisms,
\Cref{tab:imagenet_architecture} compares
non-hybrid backbones.
We distinguish hybridization by the combination
of distinct context-mixing operators.
CoAtNet~\cite{dai2021coatnet},
MambaVision~\cite{hatamizadeh2025mambavision},
and VSSD~\cite{shi2025vssd} employ different
spatial mixing blocks across their backbones.
Spatial-Mamba~\cite{xiao2025spatial} instead
constructs a hybrid context-mixing block by
combining two distinct operators:
Mamba-style state propagation and
dilated-convolution-based state fusion.
In contrast, ScaleState builds its context-mixing
operator around scale-wise regional state recurrence,
with patch-conditioned readouts delivering the
aggregated context to individual patches.
For completeness, we extend the comparison to these hybrid backbones in the supplementary material, using the same ScaleState models. As shown in \Cref{sec:sup_backbone_comparisons}, ScaleState
requires fewer MACs than all four hybrid
backbones at both model scales, while
surpassing CoAtNet and MambaVision
in Top-1 accuracy.

Across both tiny and base scales, ScaleState
requires the fewest reported MACs among the
compared backbones (\Cref{tab:imagenet_architecture}).
At the tiny scale, ScaleState-T achieves
82.6\% Top-1 accuracy with 3.7G MACs,
trailing GSPN-T (83.0\%) by 0.4 percentage points
while requiring 30.2\% fewer MACs.
At the base scale, ScaleState-B achieves
84.5\% Top-1 accuracy with 12.3G MACs,
surpassing GSPN-B (84.3\%) by 0.2 percentage points
while reducing MACs by 22.6\%.
Compared with VMamba, ScaleState matches its Top-1 accuracy
at the tiny scale while requiring 24.5\% fewer MACs,
and improves Top-1 accuracy by 0.6 percentage points
at the base scale while reducing MACs by 20.1\%.
Among non-hybrid backbones, ScaleState-B
achieves the highest Top-1 accuracy with
the lowest reported MACs at the base scale.

\subsection{Class-conditional image generation}
We further evaluate ScaleState as a generative backbone
against DiT and SiT across different model scales.
As shown in \Cref{tab:dit_sit_comparison},
ScaleState consistently outperforms both baselines
in terms of $\mathrm{FID}^{50k}$ across small, base, and large
configurations. Compared with SiT, ScaleState
reduces $\mathrm{FID}^{50k}$ from 57.6 to 51.3 at the small scale,
from 33.0 to 30.1 at the base scale, and from
18.8 to 16.2 {} at the large scale.
Notably, these improvements are achieved with
slightly lower GFLOPs at every scale, despite
modestly larger parameter counts.
These results indicate that scale-wise regional recurrence
can be an effective alternative to self-attention in flow-based generative backbones
without sacrificing generation quality.
We visualize class-conditional samples generated by
ScaleState-L/2 in Section~\ref{sec:sup_qualitative}
of the supplementary material.

\subsection{Efficiency}

We benchmark single-step inference latency against
quadratic attention (SiT~\cite{ma2024sit}),
Mamba-based scanning (Vim~\cite{zhu2024vision,fei2024scalable},
ZigMa~\cite{hu2024zigma}), and line propagation
(GSPN~\cite{wang2025parallel}).
All models use comparable B/2-scale parameter budgets
(130--141M), the same latent space, and official kernels
with compilation and CUDA graphs where supported.
For ScaleState, the recurrence depth $Z$ increases
with resolution to preserve a full-image receptive field,
while parameters are shared across levels $z\ge4$.

As shown in \Cref{tab:latency_resolution,fig:inference_graph},
ScaleState is faster than the scanning and propagation
baselines up to $1\mathrm{k}^2$, while SiT benefits
from optimized attention kernels.
At $2\mathrm{k}^2$, ScaleState achieves latency
comparable to the fastest baseline and becomes
the fastest from $4\mathrm{k}^2$ onward.
This scaling stems from its short
$O(\log N)$ recurrence depth and parallelized
regional computation within each recurrence depth,
while maintaining a full-image receptive field.
Detailed GPU implementations are provided in
\Cref{sec:sup_gpu_implementation}
of the supplementary material.

\subsection{Scaling with Model Capacity}
\label{sec:model_scaling}

We examine how ScaleState scales with model capacity
across classification and generation.
In classification, ScaleState-T trails
MambaOut-T~\cite{yu2025mambaout},
CSWin-T~\cite{dong2022cswin}, and
GSPN-T~\cite{wang2025parallel}, while requiring
fewer MACs than all three.
At the base scale, however, ScaleState-B
surpasses their counterparts while retaining
the lowest reported MACs
(\Cref{tab:imagenet_architecture}).
In generation, ScaleState consistently outperforms
SiT~\cite{ma2024sit} across S/2, B/2, and L/2,
reducing FID by 10.9\%, 8.8\%, and 13.8\%,
respectively, with the largest relative gain
at the large scale (\Cref{tab:dit_sit_comparison}).

Comparisons with GSPN in
\Cref{sec:sup_model_scaling} reveal a similar trend.
While ScaleState-B/2 trails GSPN-B/2 in reported
FID (30.1 vs. 28.7), ScaleState-L/2 achieves
a lower FID (16.2 vs. 17.25) with approximately
33\% fewer GFLOPs.
Together, these results suggest improved relative
competitiveness at larger model scales
across both tasks.

\subsection{Ablation Studies}

\paragraph{Gate and controller design.}
Table~\ref{tab:ablation_gates} compares three gate
and controller designs for hierarchical state updates.
The \emph{uniform} variant equally weights child states,
while the \emph{bottleneck (proxy-8)} variant predicts
channel- and slot-specific weights through an
eight-dimensional proxy of the regional observation.
In contrast, the \emph{group-shared} variant directly
predicts child weights from the regional observation,
sharing them across channels and state slots.
The same direct, group-shared design is applied to
the other controllers.
Despite this coarser sharing, the group-shared variant
achieves the highest Top-1 accuracy (89.16\%),
surpassing the uniform (88.64\%) and bottleneck
(88.92\%) variants at comparable computational cost.
These results favor direct regional conditioning
with structured coefficient sharing over uniform
weighting or fine-grained proxy-based prediction.
We adopt the group-shared design as our default.
Further parameterization details are provided in
\Cref{sec:sup_gate_controller_design}
of the supplementary material.

\begin{table}[t]
\centering
\caption{
\textbf{Gate and controller design ablation.}
We compare three gate and controller designs in ScaleState-B on ImageNet-100
($224\times224$).
All variants are trained for 300 epochs.
}
\label{tab:ablation_gates}
\begin{tabular}{lrrr}
\toprule
Design & Params (M) & MACs (G) & Top-1 (\%) $\uparrow$ \\
\midrule
Uniform & 90 & 12.3 & 88.64 \\
Bottleneck  & 94 & 12.4 & 88.92 \\
Group-shared & 98 & 12.3 & \textbf{89.16} \\
\bottomrule
\end{tabular}
\end{table}

\begin{table}[t]
\centering
\caption{
\textbf{Regional observation design.}
Observation parameters count only the learned observation
projections across all blocks and scales in each configuration.
We report best validation Top-1 accuracy over 300 training epochs
on ImageNet-100 ($224\times224$).
}
\label{tab:ablation_observation}
\begin{tabular}{lrr}
\toprule
Observation & Obs. params (M) & Top-1 (\%) $\uparrow$ \\
\midrule
Hierarchical & \textbf{2.11}  & 89.16 \\
Direct       & 17.50 & 89.12 \\
\bottomrule
\end{tabular}
\end{table}

\paragraph{Regional observation design.}
We compare our hierarchical observation pyramid
with a direct alternative that projects all patch
features within each region into $S_z$ slots,
bypassing recursive aggregation.
To maintain comparable overall parameter budgets,
we reduce the backbone width of the direct variant.
As shown in \Cref{tab:ablation_observation},
the hierarchical design requires substantially fewer
observation parameters (2.11M vs.\ 17.50M),
while achieving comparable Top-1 accuracy
(89.16\% vs.\ 89.12\%).
These results support hierarchical observation
as a parameter-efficient approach to representing
regional context.
Further details of the direct observation and
model adjustments are provided in
\Cref{sec:sup_observation_design}
of the supplementary material.

\paragraph{Cumulative ablation.}
Table~\ref{tab:ablation_dataflow} evaluates two successive
modifications to the baseline.
We first apply level-drop regularization, which randomly
masks scale-wise patch updates while preserving
state recurrence.
This improves Top-1 accuracy from 89.16\% to 89.22\%.
We then replace direct patch updates with accumulated patch updates.
In the direct patch update variant, each scale $z$ receives hidden states
propagated from the preceding scale and constructs
regional observations from patch features updated
by earlier scales.
In contrast, accumulated updates keep input features
fixed across scales, summing the scale-wise updates
and applying them only once at the end of each block.
This reduces inter-scale dependencies in patch feature
computation, improving GPU efficiency and
increasing accuracy to 89.44\%.

\begin{table}[t]
\centering
\caption{
\textbf{Cumulative ablation of ScaleState design.}
All variants use ScaleState-B on ImageNet-100 ($224\times224$).
}
\label{tab:ablation_dataflow}
\begin{tabular}{lr}
\toprule
Variant & Top-1 (\%) $\uparrow$ \\
\midrule
Group-shared direct patch update & 89.16 \\
+ Level drop regularization  & 89.22 \\
+ Accumulated patch update & \textbf{89.44} \\
\bottomrule
\end{tabular}
\end{table}

\begin{table}[t]
\centering
\small
\caption{
\textbf{Functional analysis of hierarchical state interactions.}
We apply inference-time interventions to a trained
ScaleState-T on ImageNet-1K without retraining.
$\Delta$ denotes the Top-1 accuracy change relative
to the unmodified baseline (82.65\%).
}
\label{tab:functional_analysis}
\setlength{\tabcolsep}{5pt}
\resizebox{\linewidth}{!}{%
\begin{tabular}{@{}lrr@{}}
\toprule
Intervention
& Top-1 (\%) $\uparrow$
& $\Delta$ (pp) \\
\midrule
w/o Observation injection
& 65.86 & $-16.79$ \\
w/o Child state propagation
& 79.60 & $-3.05$ \\
Slot-averaged readout
& 73.70 & $-8.95$ \\
w/o Root-state readout
& 77.28 & $-5.37$ \\
Misaligned patch--state mapping
& 76.90 & $-5.75$ \\
Misaligned regional states
& 64.22 & $-18.43$ \\
\bottomrule
\end{tabular}%
}
\end{table}

\paragraph{Functional analysis.}
We examine the contributions of
components of ScaleState through inference-time
interventions (\Cref{tab:functional_analysis}).
Assigning patches to non-corresponding regional states
reduces accuracy by 18.43 percentage points (pp), even
with patch-conditioned readouts.
Misalignment of patch-conditioned readouts also substantially
degrades performance by 5.75 pp.
Together, these results highlight the importance
of both accessing the corresponding regional state
and retrieving context in a patch-specific manner.

Within the hidden-state transformation, removing
child-state propagation and observation injection
reduces Top-1 accuracy by 3.05 and 16.79 pp,
respectively.
These results indicate that both information
propagated from child states and region-specific
observations make substantial contributions
to regional state formation.

Averaging state slots before readout reduces
accuracy by 8.95 pp, suggesting that different
slots construct complementary regional context.
Removing root-state readout reduces
accuracy by 5.37 pp, demonstrating the
contribution of coarse-scale context to prediction.
Together, these results show that both regional
state formation and effective retrieval of
multi-scale context are essential to ScaleState.
Further analyses are provided in
\Cref{sec:sup_scale_analysis}
of the supplementary material.

\section{Conclusion}

We introduce ScaleState, a scan-free selective SSM
that propagates regional hidden states across scales
and retrieves context through patch-conditioned
readouts. ScaleState achieves competitive classification accuracy,
improves generation quality over SiT across three model scales,
and delivers a $12.3\times$ single-step speedup over FlashAttention-based SiT
at $8\mathrm{k}^2$, demonstrating its potential
as an effective general vision backbone.

\section*{LLM Usage Statement}
We used generative AI tools, including ChatGPT (OpenAI) and OpenAI Codex, to assist with refining author-written text, related-work descriptions and citations, experimental code implementation, analysis of experimental results, and figure labels and visual presentation. All research ideas, hypotheses, methodological developments, experimental designs, scientific claims, manuscript organization, and conceptual designs of figures and tables were independently developed by the authors. No generative AI tools were used for dataset creation, synthetic data generation, or annotation. All AI-assisted outputs were reviewed and verified by the authors, who take full responsibility for the scientific claims, experimental results, and final content of this work.
{
    \small
    \bibliographystyle{ieeenat_fullname}
    \bibliography{main}
}

\clearpage
\setcounter{page}{1}
\maketitlesupplementary

\section{Implementation Details}
\label{sec:sup_implementation}

\subsection{Model Configurations}
\label{sec:sup_configurations}

\Cref{tab:rz_configuration,tab:rz_generation_configuration}
summarize the architectures and training settings for
classification and generation, respectively.

\begin{table}[!t]
\centering
\caption{
\textbf{Classification architectures and training settings.}
Grid is the token resolution for a $224\times224$ input;
widths and block counts are given as T\,/\,B.
Both models share the same stage-wise slot schedules.
The ImageNet-1K recipe is shared except for rows marked (T\,/\,B),
which list values for ScaleState-T\,/\,ScaleState-B.
}
\label{tab:rz_configuration}
\label{tab:imagenet_training_settings}
\small
\setlength{\tabcolsep}{3pt}
\textit{Architecture}\par\vspace{3pt}
\begin{tabular*}{\linewidth}{@{\extracolsep{\fill}}ccccc@{}}
\toprule
Stage & Grid & Width & Blocks & Slots $(S_0,\ldots,S_Z)$ \\
\midrule
1 & $56\times56$ & 80 / 104  & 2 / 4  & $(1,2,3)$ \\
2 & $28\times28$ & 160 / 208 & 2 / 4  & $(1,2,3)$ \\
3 & $14\times14$ & 320 / 416 & 7 / 15 & $(1,2,3,4,6)$ \\
4 & $7\times7$   & 640 / 832 & 2 / 4  & $(1,2,3,4)$ \\
\bottomrule
\end{tabular*}
\par\vspace{6pt}
\textit{Training recipe}\par\vspace{3pt}
\footnotesize
\setlength{\tabcolsep}{4pt}
\renewcommand{\arraystretch}{1.1}
\begin{tabularx}{\columnwidth}{@{}
>{\raggedright\arraybackslash}p{0.40\columnwidth}
>{\raggedright\arraybackslash}X@{}}
\toprule
\textbf{Setting} & \textbf{Value} \\
\midrule

\multicolumn{2}{@{}l}{\textit{Optimization}} \\[1pt]
Epochs                    & 300 \\
Batch size                & 1,024 \\
Optimizer                 & AdamW, $(\beta_1,\beta_2)=(0.9,0.999)$ \\
Peak / min.\ LR           & $10^{-3}$ / $10^{-5}$ \\
LR schedule               & Cosine, 20-epoch linear warmup \\
Weight decay              & 0.05 \\
Gradient clipping         & 5.0 \\
EMA decay                 & 0.9999 \\
Precision                 & BF16 mixed \\

\midrule
\multicolumn{2}{@{}l}{\textit{Regularization}} \\[1pt]
Stochastic depth (T\,/\,B) & 0.2 / 0.5 \\
MESA weight (T\,/\,B)    & 1.0 / 2.0, from epoch 75 \\
Write dropout ($z_1,z_2$) & 0.1 (stage 3), 0.2 (stage 4), 0 otherwise \\
Label smoothing           & 0.1 \\

\midrule
\multicolumn{2}{@{}l}{\textit{Data augmentation}} \\[1pt]
Random resized crop       & $224\times224$, scale $[0.08,1]$ \\
RandAugment               & (9, 0.5) \\
Mixup / CutMix            & 0.8 / 1.0 \\
Random erasing            & 0.25 \\
Test crop ratio           & 0.875 \\

\bottomrule
\end{tabularx}
\end{table}

\begin{table}[!t]
\centering
\caption{
\textbf{Generation architectures and training settings.}
All variants operate on a $16\times16$ token grid
($2\times2$ patches on $32\times32\times4$ VAE latents),
use the slot schedule $(1,2,3,4,6)$,
and set the inner and FFN expansion ratios to
$1.5$ and $3.1875$, respectively.
All model sizes share the ImageNet $256\times256$ generation recipe.
}
\label{tab:rz_generation_configuration}
\label{tab:generation_settings}
\small
\setlength{\tabcolsep}{8pt}
\textit{Architecture}\par\vspace{3pt}
\begin{tabular*}{\linewidth}{@{\extracolsep{\fill}}lcc@{}}
\toprule
Model & Width & Blocks \\
\midrule
ScaleState-S/2 & 384  & 12 \\
ScaleState-B/2 & 768  & 12 \\
ScaleState-L/2 & 1024 & 24 \\
\bottomrule
\end{tabular*}
\par\vspace{6pt}
\textit{Training recipe}\par\vspace{3pt}
\footnotesize
\setlength{\tabcolsep}{4pt}
\renewcommand{\arraystretch}{1.1}
\begin{tabularx}{\columnwidth}{@{}
>{\raggedright\arraybackslash}p{0.40\columnwidth}
>{\raggedright\arraybackslash}X@{}}
\toprule
\textbf{Setting} & \textbf{Value} \\
\midrule

\multicolumn{2}{@{}l}{\textit{Data}} \\[1pt]
Preprocessing             & Center crop, horizontal flip \\
VAE (training)            & \texttt{sd-vae-ft-ema} \\
VAE (decoding)            & \texttt{sd-vae-ft-mse} \\

\midrule
\multicolumn{2}{@{}l}{\textit{Optimization}} \\[1pt]
Objective                 & Linear flow matching, $t\sim\mathcal{U}(0,1)$ \\
Training iterations       & 400K \\
Batch size                & 256 \\
Optimizer                 & AdamW, $(\beta_1,\beta_2)=(0.9,0.999)$ \\
Learning rate             & $10^{-4}$, constant, no warmup \\
Weight decay              & 0 \\
Class-label dropout       & 0.1 \\
EMA decay                 & 0.9999 \\
Precision                 & BF16 mixed \\

\midrule
\multicolumn{2}{@{}l}{\textit{Sampling and evaluation}} \\[1pt]
Weights                   & EMA \\
Sampler                   & Heun ODE, 125 steps (250 NFE) \\
CFG scale                 & 1.0 \\
Metric                    & FID-50K, ADM evaluator \\

\bottomrule
\end{tabularx}
\end{table}

\begin{table*}[!t]
\centering
\caption{
\textbf{ImageNet-1K classification at $224\times224$.}
We compare ScaleState with architectural variants and hybrid backbones at tiny and base scales.
Paired entries follow the variant order in each model name.
Baseline Top-1 accuracies are taken from the original papers.
For ScaleState, we measure accuracy and throughput using the same BF16 implementation.
We benchmark the authors' implementations except for CoAtNet, for which we use
\texttt{timm}. QuadMamba and CoAtNet are timed with randomly initialized weights.
We measure throughput (img/s) on a single NVIDIA RTX A6000 under BF16 autocast
using identical GPU-resident batches of 128 images and report the median over
five CUDA-synchronized runs after warm-up.
Timings for ScaleState and MambaVision include the GPU input copy and CUDA Graph replay.
Both released GG-SSM backbones ran out of memory (\textsc{oom}) during feature extraction.
}
\label{tab:imagenet_architecture_hybrid}
\small
\setlength{\tabcolsep}{3pt}
\renewcommand{\arraystretch}{1.05}
\renewcommand{\tabularxcolumn}[1]{m{#1}}

\begin{tabularx}{\textwidth}{@{}l>{\raggedright\arraybackslash}Xrrrr@{}}
\toprule
\multicolumn{1}{@{}l}{\multirow{2}{*}{Model}}
& \multicolumn{1}{l}{\multirow{2}{*}{Architecture}}
& \multicolumn{1}{c}{Params}
& \multicolumn{1}{c}{MACs}
& \multicolumn{1}{c}{Top-1}
& \multicolumn{1}{c}{Throughput} \\
& & \multicolumn{1}{c}{(M)}
& \multicolumn{1}{c}{(G)}
& \multicolumn{1}{c}{(\%) $\uparrow$}
& \multicolumn{1}{c}{(img/s) $\uparrow$} \\
\midrule

QuadMamba-(S/B)~\cite{xie2024quadmamba}
& Adaptive quadtree partition $\rightarrow$ SSM scanning
& 31 / 50 & 5.5 / \textbf{9.3} & 82.4 / 83.8 & 618.3 / 419.3 \\
\addlinespace[2pt]

MambaTreeV-(T/B)~\cite{xiao2024mambatree}
& Neighbor graph $\rightarrow$ MST $\rightarrow$ tree SSM
& 30 / 91 & 4.8 / 15.1 & 83.4 / 84.8 & 228.9 / 108.8 \\
\addlinespace[2pt]

GG-SSM-(T/B)~\cite{zubic2025gg}
& Feature graph $\rightarrow$ MST $\rightarrow$ graph SSM
& 28 / 87 & 4.4 / 14.1 & 83.6 / 84.9 & \textsc{oom} / \textsc{oom} \\

\midrule

CoAtNet-(0/2)~\cite{dai2021coatnet}
& MBConv blocks + self-attention blocks
& 25 / 75 & 4.2 / 15.7 & 81.6 / 84.1 & 1,860.4 / 772.2 \\
\addlinespace[2pt]

MambaVision-(T/B)~\cite{hatamizadeh2025mambavision}
& Conv blocks + (SSM $\parallel$ Conv) + attention blocks
& 32 / 98 & 4.4 / 15.0 & 82.3 / 84.2 & \textbf{3,862.1} / \textbf{1,654.3} \\
\addlinespace[2pt]

VSSD-(T/B)~\cite{shi2025vssd}
& NC-SSD blocks + attention blocks
& 28 / 89 & 5.0 / 16.1 & \textbf{83.8} / \textbf{85.4} & 1,128.7 / 387.3 \\
\addlinespace[2pt]

Spatial-Mamba-(T/B)~\cite{xiao2025spatial}
& SSM + dilated DWConv state fusion ($d=1,3,5$)
& 27 / 96 & 4.5 / 15.8 & 83.5 / 85.3 & 938.6 / 424.8 \\

\midrule

\textbf{ScaleState-(T/B)} (ours)
& Regional SSM
& 31 / 99 & \textbf{3.7} / 12.3 & 82.6 / 84.5 & \underline{2,932.6} / \underline{1,060.8} \\

\bottomrule
\end{tabularx}
\end{table*}

\subsection{Classification Training}
\label{sec:sup_classification_training}

\Cref{tab:rz_configuration} lists the ImageNet-1K~\cite{russakovsky2015imagenet} training
settings alongside the classification architectures.
ScaleState-T and ScaleState-B share all settings except the
strength of stochastic depth and MESA regularization~\cite{du2022sharpness}.
MESA supervises the model with soft targets predicted by
the EMA model on the same augmented batch.
We report single-crop Top-1 accuracy on the
ImageNet-1K validation set at $224\times224$ resolution.

\subsection{Generation Training}
\label{sec:sup_generation_training}

All ScaleState variants for class-conditional ImageNet
$256\times256$ generation are trained in the latent space
of a frozen pretrained VAE with the same recipe,
summarized alongside the architectures in \cref{tab:rz_generation_configuration}.
Class labels are randomly dropped during training to support
classifier-free guidance; unless otherwise noted, we report
FID without guidance (CFG scale $1.0$).

\section{GPU Implementation}
\label{sec:sup_gpu_implementation}

ScaleState processes regional states in parallel
within each scale, while recurrence proceeds
sequentially only across scales.
To exploit this structure, we adopt channels-last
layouts and optimize regional state transitions
and dense patch readouts to reduce intermediate
materialization and memory overhead.

\paragraph{Classification.}
Each regional block builds the observation pyramid recursively from its input
patch features using differentiable linear projections. All scales read the
same block-entry features and accumulate their residual updates separately.
We compute the seed projection and all per-scale query and skip projections
in a single matrix multiplication. We mask invalid children before normalizing
the gates in FP32. For $z\geq 2$, we contract regional states with the readout
weights before applying patch queries, avoiding explicit per-token, per-slot
coefficients. During training, we compile the blocks with \texttt{torch.compile}
and capture the forward and backward passes of selected late-stage blocks
with CUDA Graphs. For BF16 inference, we fuse child gating with state transport
and replay the full classifier forward pass with a fixed-batch CUDA Graph.

\paragraph{Generation.}
We employ specialized CUDA kernels for regional
observation aggregation, fused state writeback
and normalization, and local $7\times7$ depthwise
convolution.
These kernels reduce intermediate tensor
materialization and redundant memory accesses.
Matrix multiplications use cuBLAS, while remaining
element-wise operations are fused using
\texttt{torch.compile}.
The entire model forward pass is captured
as a single CUDA Graph.

Both implementations use BF16 mixed precision.
Generation additionally employs FP32 accumulation
and an FP32 input carrier.
These optimizations preserve the model equations
and parameters, with minor numerical differences
due to mixed precision and operation reordering.

\section{Additional Backbone Comparisons}
\label{sec:sup_backbone_comparisons}

\subsection{Extended Comparison}
\label{sec:sup_architecture_comparison}

\Cref{tab:imagenet_architecture_hybrid} first compares ScaleState
with backbones employing dynamic spatial propagation.
QuadMamba~\cite{xie2024quadmamba} constructs locality-aware scan sequences
through adaptive quadtree partitioning, while
MambaTreeV~\cite{xiao2024mambatree} and GG-SSM~\cite{zubic2025gg} derive tree-based propagation
structures from spatial or feature graphs.
Unlike these approaches, ScaleState performs
recurrence directly across scales without
constructing input-dependent propagation paths,
enabling parallel computation across regions.
At the tiny and base scales, ScaleState achieves
$4.7\times$ and $2.5\times$ higher throughput
than QuadMamba, and $12.8\times$ and $9.8\times$
higher throughput than MambaTreeV, respectively.
Notably, ScaleState-B achieves 84.5\% Top-1 accuracy
with 12.3G MACs, trailing MambaTreeV-B and GG-SSM-B
by only 0.3 and 0.4 percentage points,
respectively, while requiring fewer MACs.
GG-SSM throughput measurements are unavailable.

We further compare ScaleState with hybrid backbones
that combine complementary token-mixing mechanisms.
CoAtNet~\cite{dai2021coatnet} and MambaVision~\cite{hatamizadeh2025mambavision} integrate convolutional
and attention-based blocks, while VSSD~\cite{shi2025vssd} combines
non-causal SSD with attention and Spatial-Mamba~\cite{xiao2025spatial}
fuses dilated convolutional features into SSM states.
Without relying on such hybrid mixing,
ScaleState outperforms CoAtNet and MambaVision
in accuracy with fewer MACs at both scales.
Although VSSD and Spatial-Mamba achieve higher
classification accuracy, ScaleState delivers
$2.6\times$ and $3.1\times$ higher throughput
at the tiny scale, and $2.7\times$ and $2.5\times$
at the base scale, respectively.
MambaVision achieves the highest throughput,
while ScaleState consistently ranks second
among the measured models at both scales.
These results demonstrate that scale-wise
recurrence provides a competitive
accuracy--efficiency trade-off with
high practical throughput, without requiring
hybrid mixing or adaptive propagation paths.

\subsection{Scaling Across Model Sizes}
\label{sec:sup_model_scaling}

The classification results in \Cref{tab:imagenet_architecture} of the
main paper and the generation results in \Cref{tab:sup_generation_scaling}
demonstrate the favorable scaling behavior of ScaleState across model sizes.
In classification, ScaleState remains computationally
efficient at the tiny scale and achieves the highest
Top-1 accuracy among the compared models at the base scale.
Similarly, in generation, ScaleState becomes more competitive
at larger model sizes, outperforming GSPN-L/2 in FID
with substantially fewer GFLOPs.
These results highlight the effectiveness and scalability
of scale-wise recurrence across both tasks.

\begin{table}[t]
\centering
\caption{
\textbf{Generation performance across model sizes.}
ImageNet-1K class-conditional generation at
$256\times256$ after 400K training iterations
without classifier-free guidance.
GSPN uses 250 DDPM steps, while ScaleState
uses Heun sampling with 250 NFEs.
}
\label{tab:sup_generation_scaling}
\begin{tabular}{lrrr}
\toprule
Model
& \shortstack{Params\\(M)}
& GFLOPs
& FID$^{50\mathrm{k}}$ $\downarrow$ \\
\midrule

GSPN-B/2~\cite{wang2025parallel}
& 137 & 36.18 & \textbf{28.7} \\
\textbf{ScaleState-B/2} (ours)
& 138 & \textbf{22.29} & 30.1 \\

\midrule

GSPN-L/2~\cite{wang2025parallel}
& 443 & 118.15 & 17.25 \\
\textbf{ScaleState-L/2} (ours)
& 478 & \textbf{78.90} & \textbf{16.2 } \\

\bottomrule
\end{tabular}
\end{table}

\section{Understanding ScaleState}
\label{sec:sup_scale_analysis}

\paragraph{Constructing regional states.}
Keeping observation injection active, we progressively restore child-state
propagation at inference by increasing its multiplier from $0.0$ to $1.0$
in steps of $0.2$ (\Cref{tab:scalestate-child-sweep-models}).
Top-1 accuracy improves as propagation is restored, from $79.6\%$ to $82.6\%$ for ScaleState-T
and from $82.7\%$ to $84.5\%$ for ScaleState-B.
This recovery indicates that the trained models benefit from propagated
child context alongside regional observations.
To verify that this gain is not merely an artifact of inference-time distribution shift, retraining ScaleState-B from scratch without child-state recurrence on ImageNet-100, while retaining the observation pyramid and readouts, still reduces Top-1 accuracy by 0.4 pp (89.44\% to 89.04\%; \Cref{sec:sup_child_state_ablation}, \Cref{tab:ablation_child_state_training}).

To interpret this gain, we analyze ScaleState-T at full propagation
(stage~3, block~7, $z=2$), randomly selecting one unpadded parent per
image from 10,000 ImageNet-1K validation images.
\Cref{tab:regional-peak-frequency-tiny} summarizes the peak positions.
Observations most often peak at the top left ($54.0\%$), whereas
child states most often peak at the bottom right ($33.0\%$).
The two paths peak at different positions in $55.0\%$ of parents,
suggesting complementary contributions from input-derived observations
and context transformed through child-state recurrence.

\begin{table}[t]
  \centering
  \small
  \caption{
\textbf{Effect of child-state propagation.}
Top-1 accuracy (\%) on the 50,000-image ImageNet-1K validation set.
We scale the child-state contribution while retaining observation injection
at every parent; $1.0$ denotes full propagation.
}
  \label{tab:scalestate-child-sweep-models}
  \begin{tabular}{@{}lrrrrrr@{}}
    \toprule
         & \multicolumn{6}{c}{Child-state propagation multiplier} \\
    \cmidrule(l){2-7}
    Model & 0.0 & 0.2 & 0.4 & 0.6 & 0.8 & 1.0 \\
    \midrule
    ScaleState-T & 79.6 & 80.6 & 81.4 & 82.1 & 82.4 & \textbf{82.6} \\
    ScaleState-B & 82.7 & 83.3 & 83.8 & 84.2 & 84.3 & \textbf{84.5} \\
    \bottomrule
  \end{tabular}
\end{table}

\begin{table}[t]
  \centering
  \small
  \setlength{\tabcolsep}{3pt}
  \caption{
  \textbf{Peak contribution frequencies across child regions.}
  For ScaleState-T at stage~3, block~7, $z=2$, we evaluate one unpadded
  parent per image on 10,000 ImageNet-1K validation images.
  Entries give the percentage of parents in which each child's
  contribution vector has the largest $L_2$ norm in its path.
  }
  \label{tab:regional-peak-frequency-tiny}
  \begin{tabular*}{\linewidth}{@{\extracolsep{\fill}}lcccc@{}}
    \toprule
    & \multicolumn{4}{c}{Child position (row, column)} \\
    \cmidrule(l){2-5}
    Path & $(0,0)$ & $(0,1)$ & $(1,0)$ & $(1,1)$ \\
    \midrule
    Observation        & \textbf{54.0} & 14.8 & 17.3 & 13.9 \\
    Child hidden state & 15.5 & 27.5 & 23.9 & \textbf{33.0} \\
    \bottomrule
  \end{tabular*}
\end{table}

\paragraph{Learning how to read regional state.}
Patches in the same region share a hidden state, but compute their own
readout coefficients from their features to weight its slots.
We measure within-region variation as the sum of squared deviations from
each regional mean, normalized by the sum of squared coefficient norms
(Table~\ref{tab:same-region-read-coefficients}). It is zero when all
patches use identical coefficients. For both models, variation at \(z_3\)
and \(z_4\) is higher than at \(z_1\) and \(z_2\), peaking at \(z_3\)
(68.2\% for Tiny and 75.4\% for Base). At coarser scales, each state
covers more patches and supplies broader context. The higher variation
indicates that these patches apply more differentiated weights when
reading from this shared context. The mean cosine similarities at \(z_3\),
0.324 for Tiny and 0.243 for Base, also show differences in the directions
of the readout coefficients.

\begin{table}[t]
  \centering
  \small
  \setlength{\tabcolsep}{4pt}
  \caption{
\textbf{Readout coefficient variation within shared regions.}
We analyze normalized variation (\%) and mean pairwise cosine
similarity of readout coefficients among patches sharing a regional state.
Results are averaged over 4,000 ImageNet-1K validation images
and all blocks containing each level.
}
  \label{tab:same-region-read-coefficients}
  \begin{tabular*}{\linewidth}{@{\extracolsep{\fill}}lcccc@{}}
    \toprule
      & \multicolumn{2}{c}{Variation (\%)}
      & \multicolumn{2}{c}{Mean cosine} \\
    \cmidrule(lr){2-3}\cmidrule(l){4-5}
    Shared region & Tiny & Base & Tiny & Base \\
    \midrule
    \(z_1\) (\(2\times2\) patches)   & 26.73 & 31.76 & 0.651 & 0.581 \\
    \(z_2\) (\(4\times4\) patches)   & 52.72 & 57.93 & 0.437 & 0.383 \\
    \(z_3\) (\(8\times8\) patches)   & 68.23 & 75.41 & 0.324 & 0.243 \\
    \(z_4\) (\(16\times16\) patches) & 60.23 & 61.92 & 0.418 & 0.401 \\
    \bottomrule
  \end{tabular*}
\end{table}

\paragraph{Does every scale contribute?}
Each scale \(z\) updates the patch features through a patch-conditioned readout.
We remove one scale's update from every block using it across all stages
(Table~\ref{tab:scalestate-write-models}).
Removing any scale lowers Top-1 accuracy in both models.
The two most widely used scales, \(z_1\) and \(z_2\), yield the largest drops:
\(z_1\) for Tiny (34.10 percentage points) and \(z_2\) for Base (61.47 points).
The coarser scales \(z_3\) and \(z_4\) also contribute:
even \(z_4\), used only in stage~3, causes drops of
5.16 points in Tiny and 3.12 points in Base.

\begin{table}[t]
  \centering
  \small
  \setlength{\tabcolsep}{3pt}
  \caption{
\textbf{Contribution of writeback at each scale.}
Top-1 accuracy (\%) and changes (percentage points)
after removing one scale's writeback on the 50,000-image ImageNet-1K
validation set.
Reference accuracies are 82.6\% for Tiny and 84.5\% for Base.
In every block containing the selected scale, we remove its write vector after scale blending, including the skip contribution.
}
  \label{tab:scalestate-write-models}
  \begin{tabular*}{\linewidth}{@{\extracolsep{\fill}}lcccc@{}}
    \toprule
    & \multicolumn{2}{c}{Tiny} & \multicolumn{2}{c}{Base} \\
    \cmidrule(lr){2-3}\cmidrule(l){4-5}
    Scale & Top-1 Accuracy & \(\Delta\) (pp) & Top-1 Accuracy & \(\Delta\) (pp) \\
    \midrule
    \(z_1\) & \(48.5\) & \(-34.1\) & \(67.1\) & \(-17.4\) \\
    \(z_2\) & \(53.9\) & \(-28.7\) & \(23.0\) & \(-61.5\) \\
    \(z_3\) & \(64.1\) & \(-18.5\) & \(80.9\) & \(-3.6\) \\
    \(z_4\) & \(77.4\) & \(-5.2\) & \(81.4\) & \(-3.1\) \\
    \bottomrule
  \end{tabular*}
\end{table}

\paragraph{Is ScaleState robust with a fixed quadtree?}
Shifting the crop by four pixels moves content by one cell on the
first-stage patch grid. This can change which patches share a quadtree
parent. Table~\ref{tab:shift_comparison} shows that at four pixels,
ScaleState-T gains 0.03 percentage points in Top-1 accuracy.
At 16 pixels, ScaleState-T and GSPN-T lose 0.11 and 0.14 points, respectively.

\section{Additional Ablation Studies}
\label{sec:sup_ablation}

\subsection{Gate and Controller Parameterizations}
\label{sec:sup_gate_controller_design}

We provide details of the three gate and controller
designs compared in \Cref{tab:ablation_gates}.
All variants aggregate child hidden states into
their parent regions but differ in how the
child-gate coefficients are predicted and shared.

\paragraph{Uniform gate.}
The uniform variant assigns equal weights to
all valid children, independently of the
regional observation:
\begin{equation}
g_{n,c}^{(z)}
=
\frac{1}{|\mathrm{ch}(n)|},
\qquad c\in\mathrm{ch}(n).
\end{equation}
Zero-padded children at region boundaries are
excluded from normalization.
The remaining learned controllers are retained.

\paragraph{Bottleneck gate (proxy-8).}
The bottleneck variant first projects the
normalized regional observation into an
eight-dimensional proxy representation.
A subsequent prediction head expands this proxy
to produce separate child-gate logits for each
channel and state slot.
The logits are normalized across valid children
to obtain input-dependent weights.
This design allows fine-grained child selection,
but requires separate coefficients for individual
state components.

\begin{table}[t]
  \centering
  \small
  \setlength{\tabcolsep}{3pt}
  \caption{
\textbf{Top-1 accuracy changes (pp) under crop shifts.}
We resize the short side to 256 pixels and shift the
$224\times224$ crop from the center by the listed distance.
Entries give changes from center-crop accuracy, averaged over four
directions (up, down, left, right) on all 50,000 ImageNet-1K
validation images.
}
  \label{tab:shift_comparison}
  \begin{tabular*}{\linewidth}{@{\extracolsep{\fill}}lrrrr@{}}
    \toprule
    Model & \(\Delta\) 1 px & \(\Delta\) 4 px & \(\Delta\) 8 px & \(\Delta\) 16 px \\
    \midrule
    ConvNeXt-T~\cite{liu2022convnet}
      & \(+0.03\) & \(+0.02\) & \(+0.03\) & \(-0.04\) \\
    Swin-T~\cite{liu2021swin}
      & \(-0.05\) & \(-0.10\) & \(-0.07\) & \(-0.20\) \\
    VMamba-T~\cite{liu2024vmamba}
      & \(-0.07\) & \(-0.04\) & \(-0.10\) & \(-0.18\) \\
    GSPN-T~\cite{wang2025parallel}
      & \(+0.01\) & \(-0.08\) & \(-0.07\) & \(-0.14\) \\
    \midrule
    \textbf{ScaleState-T (ours)}
      & \(\mathbf{-0.01}\) & \(\mathbf{+0.03}\) & \(\mathbf{+0.07}\) & \(\mathbf{-0.11}\) \\
    \bottomrule
  \end{tabular*}
\end{table}

\paragraph{Group-shared gate.}
The group-shared variant removes the intermediate
proxy and directly predicts four child-gate
logits per channel group from the normalized
regional observation.
Each prediction uses the full regional observation,
while the resulting coefficients are shared
across state slots and within groups of up to
64 channels.
Different groups receive independent predictions,
preserving input-dependent child selection with
fewer gate outputs than the slot-specific design.
The logits are normalized over valid children
using the sigmoid normalization defined in
the main method.

\paragraph{Other controllers.}
The group-shared variant also applies direct
prediction and group-wise output sharing to
the controllers for state initialization,
observation injection, and the feature skip path.
Thus, the ablation compares the combined gate
and controller parameterizations rather than
isolating changes to the child gate alone.

\subsection{Regional Observation Design}
\label{sec:sup_observation_design}

We provide details of the direct observation
alternative evaluated in
\Cref{tab:ablation_observation}.

\paragraph{Direct observation.}
The hierarchical observation pyramid recursively
merges four child observations at each scale.
In contrast, the direct variant computes each
regional observation directly from all patches
within the region.

Let $p_j$ denote the $j$-th patch in region $n$
at scale $z$, and let $s$ index the observation
slots. For each channel $e$, we compute
\begin{equation}
\begin{aligned}
\widetilde{o}_{n,e,s}^{(z)}
&=
\sum_{j=1}^{4^z}
\widetilde{W}_{e,s,j}^{(z)} x_{p_j,e},\\
\widetilde{W}_{e}^{(z)}
&\in \mathbb{R}^{S_z \times 4^z}.
\end{aligned}
\end{equation}

Each observation slot is a learned weighted sum
of all patches in the region.
The projection weights are shared across regions
at the same scale but learned separately
for each scale.
For example, a $4\times4$ region
projects 16 patches into observation slots,
without intermediate $2\times2$ observations.
Since the projection requires weights for every
patch position, its parameter count grows
with region size.

\paragraph{Parameter-matched comparison.}
The direct observation variant introduces
substantially more observation parameters.
To maintain a comparable overall model size,
we reduce its backbone width while preserving
the same regional state update and patch readout
mechanisms.

Both variants are trained for 300 epochs on
ImageNet-100, and we report their best validation
Top-1 accuracy.
The hierarchical variant uses 2.11M observation
parameters, compared with 17.50M for the direct
variant, while achieving comparable accuracy
(89.16\% vs.\ 89.12\%).
This indicates that recursive observation
aggregation substantially reduces parameter
requirements without sacrificing
performance under comparable model budgets.

\subsection{Child-State Recurrence}
\label{sec:sup_child_state_ablation}

We train an observation-only variant of ScaleState-B for 300 epochs
on ImageNet-100. It removes child-state propagation and constructs each
hidden state solely from its regional observation, with no recurrence
between hidden states. The observation pyramid and patch-conditioned
readout are retained. \Cref{tab:ablation_child_state_training} shows
that recurrence improves Top-1 accuracy from 89.04\% to
89.44\%, a gain of 0.4 percentage points with an additional 0.2G MACs.

\begin{table}[t]
  \centering
  \small
  \setlength{\tabcolsep}{3pt}
  \caption{
  \textbf{State recurrence ablation.}
  Comparison of ScaleState-B variants trained for 300 epochs on
  ImageNet-100 ($224\times224$).
  }
  \label{tab:ablation_child_state_training}
  \begin{tabular*}{\linewidth}{@{\extracolsep{\fill}}lcc@{}}
    \toprule
    Child-state recurrence & MACs (G) & Top-1 (\%) \\
    \midrule
    Without (observation only) & 12.1 & 89.04 \\
    With                       & 12.3 & \textbf{89.44} \\
    \bottomrule
  \end{tabular*}
\vspace{6pt}
\normalsize
\caption{
\textbf{Training recipe ablation.}
Comparison of ScaleState-T with and without MESA regularization~\cite{du2022sharpness}
on ImageNet-1K classification at $224\times224$ resolution.
}
\label{tab:ablation_training_recipe}
\begin{tabular*}{\linewidth}{@{\extracolsep{\fill}}lcr@{}}
\toprule
Model & MESA & Top-1 (\%) $\uparrow$ \\
\midrule
ScaleState-T & --- & 82.5 \\
ScaleState-T & \(\checkmark\) & 82.6\\
\bottomrule
\end{tabular*}
\end{table}

\subsection{Scale-wise Slot Allocation}
\label{sec:sup_slot_allocation}

We compare the default increasing slot allocation
of ScaleState-B with a uniform slot allocation
on ImageNet-100.
To maintain comparable parameter and MAC budgets,
the uniform allocation uses three state slots at every
recurrence level $z\geq1$, while retaining $S_0=1$.

\begin{table}[t]
  \centering
  \small
  \caption{
    \textbf{Scale-wise state-slot allocation.}
    Comparison of increasing and uniform slot allocations
    in ScaleState-B on ImageNet-100 ($224\times224$).
  }
  \label{tab:scalestate_slot_allocation}
  \begin{tabular*}{\linewidth}{
    @{\extracolsep{\fill}}lrr@{}
  }
    \toprule
    Slot allocation
    & MACs (G)
    & Top-1 (\%) $\uparrow$ \\
    \midrule
    Increasing (default)
    & \textbf{12.3}
    & \textbf{89.44} \\
    Uniform
    & 13.0
    & 88.98 \\
    \bottomrule
  \end{tabular*}
\end{table}

As shown in \Cref{tab:scalestate_slot_allocation},
the increasing slot allocation improves Top-1 accuracy
by 0.46 percentage points over the uniform slot allocation
with approximately 5\% fewer MACs.
These results support allocating more state slots
to coarser scales.

\subsection{Ablation Study on Training Recipe.}
We investigate the effect of MESA regularization~\cite{du2022sharpness}
on ScaleState-T.
As shown in \Cref{tab:ablation_training_recipe},
MESA improves Top-1 accuracy from 82.5\% to 82.6\%,
yielding a modest gain of 0.1 percentage points.

\section{Qualitative Results}
\label{sec:sup_qualitative}

\begin{figure*}[t]
  \centering
  \includegraphics[width=0.98\linewidth]{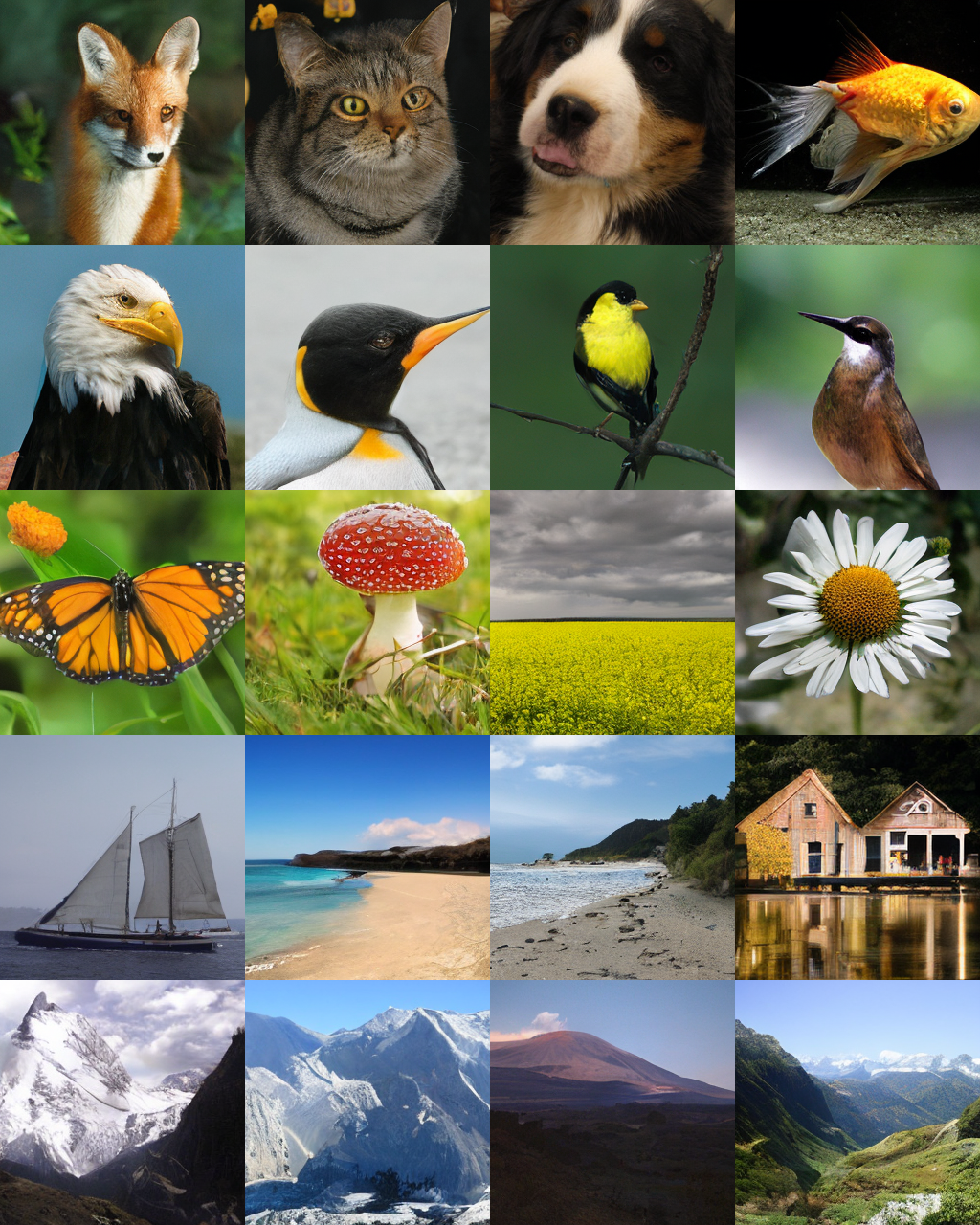}
  \caption{
Qualitative results of ScaleState-L/2 on ImageNet-1K at ($256\times$256) resolution without classifier-free guidance. We visualize samples from diverse categories, including animals, buildings, natural scenery, plants, and others.
}

  \label{fig:q1}
\end{figure*}

\Cref{fig:q1} presents additional
class-conditional samples generated by ScaleState-L/2
on ImageNet-1K at $256\times256$ resolution.
The visualizations cover diverse categories.

\begin{table}[!t]
\centering
\caption{
\textbf{Theoretical complexity of context propagation.}
$W$: computational work; $D$: sequential depth;
$T_P$: parallel time with $P$ workers.
$N$ denotes patches, $d$ feature dimensions,
and $R=\sum_z S_z$ readout slots.
Excludes projections and FFNs;
assumes direct recurrence without parallel scan.
}
\label{tab:sup_complexity}
\setlength{\tabcolsep}{3pt}
\renewcommand{\arraystretch}{1.12}

\resizebox{\columnwidth}{!}{%
\begin{tabular}{@{}lccc@{}}
\toprule
Method
& Work $W$
& Depth $D$
& Time $T_P$ \\
\midrule

Mamba (direct)~\cite{gu2023mamba}
& $O(Nd)$
& $O(N)$
& $O(Nd/P+N)$ \\

GSPN-global~\cite{wang2025parallel}
& $O(Nd)$
& $O(\sqrt{N})$
& $O(Nd/P+\sqrt{N})$ \\

\midrule

\textbf{ScaleState (ours)}
& $O(NdR)$
& $\boldsymbol{O(\log N)}$
& $O(NdR/P+\log N)$ \\

\bottomrule
\end{tabular}%
}
\end{table}

\section{Additional Efficiency Analysis}
\label{sec:sup_efficiency}

\subsection{Computational Complexity Analysis}
\label{sec:sup_complexity}

The key computational advantage of ScaleState
lies in its logarithmic recurrence depth and
parallel regional computation.
Unlike spatial recurrence, which sequentially
propagates states across image positions,
ScaleState aggregates global context through
progressively coarser regional states.
Since regions at the same scale can be
processed independently, sequential dependencies
arise only between scales.
For the exact counts below, we assume a square grid of $N$ patches
whose side length is a power of two. Each transition
halves the spatial dimensions, requiring only
\begin{equation}
Z=\log_2\sqrt{N}=O(\log N)
\end{equation}
sequential transitions to reach the root.
This substantially reduces the critical
dependency path compared with spatial recurrence.

The shallow recurrence also incurs modest
aggregation overhead.
Since the number of regions decreases
fourfold at each scale, the total number
of regional nodes is bounded by
\begin{equation}
\sum_{z=1}^{Z}N_z
=\sum_{z=1}^{Z}\frac{N}{4^z}
<\frac{N}{3}.
\end{equation}
Thus, regional aggregation requires only
$O(Nd)$ work with bounded slots per region.
The additional cost comes from multiscale readouts,
where each patch retrieves context from
$R=\sum_{z=1}^{Z}S_z$ state slots.
Crucially, these readouts are independent
across patches and can be computed in parallel.
Consequently, ScaleState achieves
\begin{equation}
\begin{aligned}
W &= O(NdR),\\
T_P &= O\left(\frac{NdR}{P}+\log N\right).
\end{aligned}
\end{equation}
With bounded slots per scale,
$R=O(\log N)$.
Overall, ScaleState combines logarithmic
sequential depth with parallelizable
regional aggregation and multiscale readouts,
enabling efficient global context propagation.

\subsection{Peak GPU Memory Analysis}
\label{sec:sup_memory}

\begin{table}[!t]
\centering
\footnotesize
\caption{
\textbf{Peak GPU memory across output resolutions.}
Measured in GiB for class-conditional generation
(batch size 1, RTX A6000).
Lowest and second-lowest memory are indicated
in \textbf{bold} and \underline{underline}, respectively.
OOM denotes out of memory.
}
\label{tab:memory_resolution}
\setlength{\tabcolsep}{2pt}
\resizebox{\columnwidth}{!}{%
\begin{tabular}{@{}lrrrrrr@{}}
\toprule
Model
& $256^2$ & $512^2$ & $1\mathrm{k}^2$
& $2\mathrm{k}^2$ & $4\mathrm{k}^2$
& $8\mathrm{k}^2$ \\
\midrule

Vim-B/2~\cite{zhu2024vision}
& 0.85 & 0.89 & 0.99
& 1.43 & \underline{3.27} & \underline{10.43} \\

ZigMa-B/2~\cite{hu2024zigma}
& 0.75 & 0.79 & \underline{0.93}
& \underline{1.41} & 3.46 & 11.16 \\

GSPN-B/2~\cite{wang2025parallel}
& \underline{0.69} & \underline{0.78} & 1.06
& 2.23 & 7.48 & 26.19 \\

\midrule

\textbf{ScaleState-B/2 (ours)}
& \textbf{0.59} & \textbf{0.66}
& \textbf{0.82} & \textbf{1.27}
& \textbf{3.18} & \textbf{10.02} \\

\bottomrule
\end{tabular}%
}
\end{table}

\begin{table}[!t]
\centering
\normalsize
\caption{
\textbf{Inference latency across batch sizes and resolutions.}
Single-step latency (ms) for the whole batch on an RTX A6000 (48\,GB),
using BF16 and $8\times$-downsampled VAE latents.
Vim and ZigMa use eager execution; other models use the faster of
default and max-autotune \texttt{torch.compile}.
\textbf{Bold}/\underline{underline}: best/second best; OOM: out of memory.
}
\label{tab:latency_batch}
\small
\setlength{\tabcolsep}{4pt}
\begin{tabular}{@{}lrrrrr@{}}
\toprule
Model
& $256^2$
& $512^2$
& $1\mathrm{k}^2$
& $2\mathrm{k}^2$
& $4\mathrm{k}^2$ \\
\midrule

\multicolumn{6}{@{}l}{\textit{Batch size = 1}} \\
\addlinespace[2pt]
GSPN-B/2~\cite{wang2025parallel}
& \underline{7.27} & 21.4 & 79.2
& 303.4 & 1{,}313 \\
Vim-B/2~\cite{zhu2024vision}
& 27.2 & 26.3 & 39.2
& 137.8 & 652 \\
ZigMa-B/2~\cite{hu2024zigma}
& 19.4 & \underline{18.6} & \underline{32.0}
& \textbf{115.0} & \underline{555} \\
\cmidrule(lr){1-6}
\textbf{ScaleState-B/2 (ours)}
& \textbf{6.35} & \textbf{11.3}
& \textbf{31.9} & \underline{116.3}
& \textbf{479} \\

\midrule
\multicolumn{6}{@{}l}{\textit{Batch size = 2}} \\
\addlinespace[2pt]
GSPN-B/2
& \underline{12.2} & 40.2 & 161.0
& 650.8 & 2{,}632 \\
Vim-B/2
& 27.1 & 26.7 & 72.1
& 270.9 & \underline{1{,}298} \\
ZigMa-B/2
& 24.1 & \underline{20.9} & \underline{68.0}
& \underline{258.9} & 1{,}312 \\
\cmidrule(lr){1-6}
\textbf{ScaleState-B/2 (ours)}
& \textbf{7.80} & \textbf{17.9}
& \textbf{56.8} & \textbf{225.8}
& \textbf{942.6} \\

\midrule
\multicolumn{6}{@{}l}{\textit{Batch size = 4}} \\
\addlinespace[2pt]
GSPN-B/2
& \underline{21.3} & 81.9 & 315.8
& 1{,}265 & 5{,}234 \\
Vim-B/2
& 29.0 & 38.0 & 135.7
& 526.5 & \underline{2{,}565} \\
ZigMa-B/2
& 23.5 & \underline{35.2} & \underline{130.2}
& \underline{504.4} & 2{,}637 \\
\cmidrule(lr){1-6}
\textbf{ScaleState-B/2 (ours)}
& \textbf{10.5} & \textbf{30.5}
& \textbf{108.9} & \textbf{445.1}
& \textbf{1{,}890} \\

\midrule
\multicolumn{6}{@{}l}{\textit{Batch size = 8}} \\
\addlinespace[2pt]
GSPN-B/2
& 38.1 & 152.6 & 578.8
& 2{,}468 & OOM \\
Vim-B/2
& 27.0 & 70.1 & 264.3
& 1{,}039 & 5{,}851 \\
ZigMa-B/2
& \underline{22.0} & \underline{65.2} & \underline{254.0}
& \underline{1{,}005} & \underline{5{,}703} \\
\cmidrule(lr){1-6}
\textbf{ScaleState-B/2 (ours)}
& \textbf{15.4} & \textbf{52.3}
& \textbf{211.4} & \textbf{883.4}
& \textbf{3{,}812} \\

\bottomrule
\end{tabular}
\end{table}

We focus on architectures with sub-quadratic computational complexity.
We measure peak GPU memory during a single inference step
of class-conditional generation backbones across output
resolutions, using batch size 1 on an RTX A6000.
All models operate on $8\times$-downsampled VAE latents.
Peak memory is defined as the maximum memory held by the
PyTorch caching allocator, including model weights,
activations, and the CUDA-graph pool, but excluding
the CUDA context.
Measurements are collected in the same runs as the
latency results in \Cref{tab:latency_resolution}.
For all compiled models, Inductor buffer reuse is disabled,
which leaves latency unchanged within $\pm1\%$.

As shown in \Cref{tab:memory_resolution},
ScaleState achieves the lowest peak memory among
the compared SSM backbones at every resolution.

\subsection{Batch-size Scaling}

We focus on architectures with sub-quadratic computational complexity.
\Cref{tab:latency_batch} compares inference latency across
batch sizes for the SSM backbones.
ScaleState achieves the lowest latency in all tested settings
except at $2\mathrm{k}^2$ with batch size 1, where ZigMa is
slightly faster (115.0 vs.\ 116.3 ms).

At $4\mathrm{k}^2$, ScaleState maintains nearly
constant per-sample latency, from 479 ms
at batch size 1 to 477 ms at batch size 8.
ZigMa's per-sample latency increases from 555 ms to 713 ms.
The speedup over ZigMa therefore grows
from $1.16\times$ to $1.50\times$
as batch size increases from 1 to 8.

\end{document}